\PassOptionsToPackage{table}{xcolor}
\documentclass[sigconf,nonacm]{acmart}
\usepackage{multirow}
\usepackage{nicefrac}
\usepackage{stfloats}
\usepackage{float}
\makeatletter
\@ifundefined{Gread@transgrouptrue}{}{\let\Gread@transgrouptrue\Gread@transgroupfalse}
\makeatother
\newcommand{\equalmark}{\textsuperscript{\textasteriskcentered}}
\newcommand{\contactmark}{\textsuperscript{\textdagger}}
\newcommand{\bylinemark}[1]{\texorpdfstring{\rlap{\smash{#1}}}{}}
\AddToHookNext{shipout/foreground}{%
  \put(\dimexpr1in+\oddsidemargin\relax,-713bp){%
    \rule{4pc}{0.4pt}}%
  \put(\dimexpr1in+\oddsidemargin\relax,-720bp){%
    \normalfont\footnotesize
    \equalmark\,These authors contributed equally to this work.\quad
    \contactmark\,Corresponding authors.}%
}

\title{A Fold Within a Fold: Protecting Sensitive Biomolecular Designs via Protein Steganography}
\author{Lixin Chen\bylinemark{\equalmark}}
\affiliation{%
  \institution{School of Engineering, Westlake University}
  \city{Hangzhou}
  \country{China}
}
\email{chenlixin@westlake.edu.cn}

\author{Jiale Zhou\bylinemark{\equalmark}}
\affiliation{%
  \institution{School of Engineering, Westlake University}
  \city{Hangzhou}
  \country{China}
}
\email{zhoujiale@westlake.edu.cn}

\author{Xun Lin\bylinemark{\contactmark}}
\affiliation{%
  \institution{School of Engineering, Westlake University}
  \city{Hangzhou}
  \country{China}
}
\email{lxlinxun@gmail.com}

\author{Zhenchao Tang}
\affiliation{%
  \institution{AI for Life Science Lab, Tencent}
  \city{Shenzhen}
  \country{China}
}
\email{lukatang@tencent.com}

\author{Yidong Song}
\affiliation{%
  \institution{School of Statistics and Data Science, Nankai University}
  \city{Tianjin}
  \country{China}
}
\email{laliofchina@gmail.com}

\author{Yizhong Liu}
\affiliation{%
  \institution{School of Cyber Science and Technology, Beihang University}
  \city{Beijing}
  \country{China}
}
\email{liuyizhong@buaa.edu.cn}

\author{Zitong Yu}
\affiliation{%
  \institution{School of Computing and Information Technology, Great Bay University}
  \city{Dongguan}
  \country{China}
}
\email{yuzitong@gbu.edu.cn}

\author{Yefeng Zheng\bylinemark{\contactmark}}
\affiliation{%
  \institution{School of Engineering, Westlake University}
  \city{Hangzhou}
  \country{China}
}
\email{zhengyefeng@westlake.edu.cn}

\renewcommand{\shortauthors}{Chen et al.}

\begin{document}

\begin{abstract}
AI-driven protein design increasingly relies on multi-stage workflows in which backbones and sequences pass among generative models, inverse-folding tools, structure predictors, shared infrastructure, and collaborators. These intermediate artifacts encode fold-level design intent and can seed candidate libraries, making them valuable biomolecular assets. Yet exchanging them in explicit backbone or sequence form exposes the underlying asset's identity and design intent. We introduce protein steganography, a protein-native representation layer that packages a structural or sequence payload inside a cover-like backbone. It carries a sensitive, reusable protein design asset through subtle geometric modulation while preserving the carrier's global appearance and the recovered payload's biological utility. We propose ProHider, which parameterizes this channel through an asymmetric retrieve--write--read mechanism. Geo-Fusion retrieves secret token semantics and structural pair relations; AP-Injector uses cover-derived atom features and typed geometric biases to write the fused payload as atom-specific coordinate codes; and modality-specific revealers recover a backbone or sequence from stego geometry. On CAMEO and CASP benchmarks, ProHider reduces average cover--stego RMSD and secret--recovery RMSD by 59.4\% and 47.4\%, respectively, relative to the strongest baseline. ProteinMPNN--AlphaFold3 refolding and downstream evaluations further show that recovered structures retain fold-level design intent and biological semantics. These results position protein steganography as a new representation primitive for low-visibility exchange in AI-driven protein design workflows.
\end{abstract}




\maketitle

\section{Introduction}
\label{intro}

\begin{figure*}[t]
    \centering
    \includegraphics[width=\textwidth]{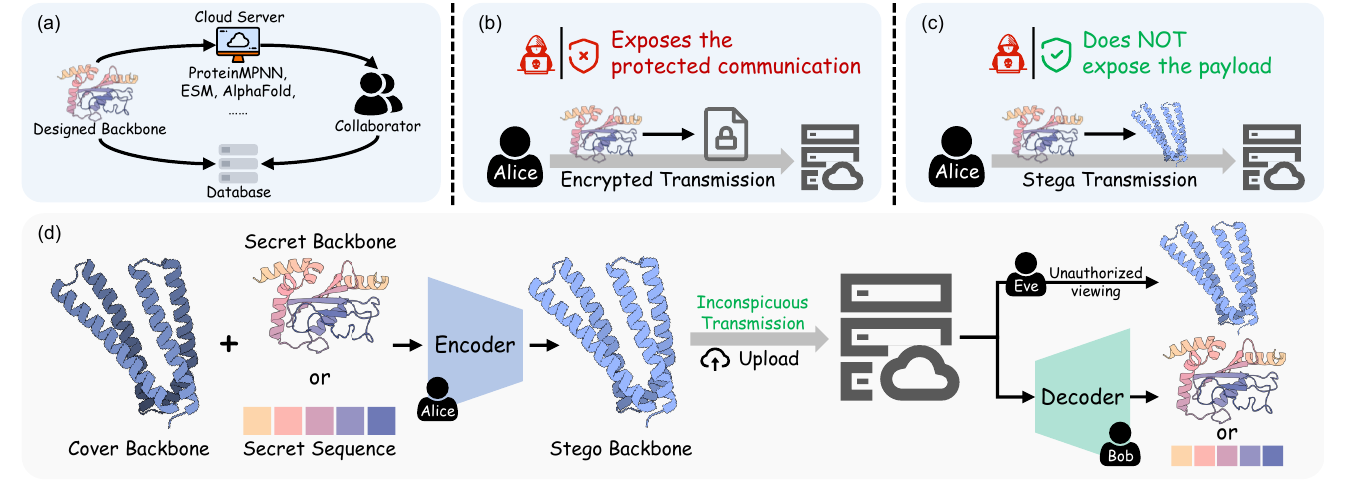}
    \Description{Workflow diagram comparing explicit protein asset transfer, encryption, steganographic transmission, and the ProHider hiding-and-recovery pipeline.}
    \vspace{-1.5em}
    \caption{\textbf{Protein steganography as a representation layer for biomolecular design assets.}
    \textbf{(a)} In modern protein design workflows, backbones and sequences are exchanged across servers, databases, and collaborators.
    \textbf{(b)} Encryption provides content confidentiality through a ciphertext representation.
    \textbf{(c)} Protein steganography represents a separate payload through globally cover-like backbone geometry.
    \textbf{(d)} \textbf{ProHider} embeds a secret backbone or sequence into a cover backbone, producing a stego backbone that stays globally close to the cover and remains decodable by the intended receiver.}
    \vspace{-0.5em}
    \label{fig:intro}
\end{figure*}

AI-driven protein design is becoming a distributed~\cite{Prihoda2026Ovo}, multi-stage~\cite{Koh2025, woolfson2025computational} scientific workflow. A backbone generated by models such as RFdiffusion or Chroma can be passed to ProteinMPNN for inverse folding, refolded by structure predictors, ranked by computational pipelines, and exchanged among laboratories, cloud services, and external collaborators~\cite{Koh2025, Listgarten2026, woolfson2025computational, alphafold2, alphafold3, ProteinMPNN2022, RFdiffusion2023, Chroma2023}. These intermediate artifacts are operational design specifications: a backbone encodes fold-level design intent and can seed a candidate sequence library, while a selected sequence identifies a concrete construct for subsequent evaluation. Their growing role across the design lifecycle is turning protein structures and sequences into transferable biomolecular assets~\cite{chen2025watermark, foldmark}.

As these assets cross model, infrastructure, and organizational boundaries, their exposed form may reveal a candidate fold, a selected sequence, a target family, or the current direction of a design campaign before experimental validation. Existing safeguards cover complementary dimensions of this workflow: encryption protects content~\cite{Senf2021}, access control regulates authorization~\cite{Voisin2021}, federated learning supports collaborative model training~\cite{Hanser2023, Hanser2025}, and watermarking records provenance or attribution~\cite{chen2025watermark, foldmark, molmark}. However, none of them provides a protein-native way to decouple the backbone visible to a backbone-oriented workflow from the sensitive design asset being transferred. Protein steganography adds this representation-level capability: within a channel that already carries protein backbones, a sensitive design asset can travel without appearing in its original structural or sequence form.

We formalize this capability as \textbf{Protein Steganography}. As illustrated in Figure~\ref{fig:intro}, Alice embeds a secret backbone or amino-acid sequence into an unrelated cover backbone and transmits the resulting stego backbone. Bob reconstructs the design asset with the learned decoder, while a passive observer sees a backbone whose global geometry remains close to the cover. The stego structure serves as a protein-native transport representation that can move through backbone-centric storage and collaboration workflows. Together with encryption, access control, and provenance mechanisms, this representation layer supports low-visibility exchange of pre-publication design hypotheses across computational and organizational boundaries.

Realizing this workflow-level capability, however, is not a direct extension of existing image or video steganography. Conventional media are organized around regular spatial or temporal neighborhoods, allowing hiding mechanisms to exploit correlations among nearby pixels or frames. A protein backbone instead derives its meaning from a hierarchy of molecular relationships: covalent connections constrain sequentially adjacent residues, long-range contacts organize the global fold, and chemically distinct backbone atoms play different structural roles. The payload is also fundamentally different. Rather than hiding a short message or ownership identifier, protein steganography must transmit an entire backbone or residue sequence whose relational structure and computational design information remain recoverable. It must therefore encode a high-dimensional molecular object through small coordinate changes while jointly controlling carrier distortion, full-payload recovery, and structural consistency. This combination calls for a hiding mechanism that treats proteins as relational geometric objects rather than regularly arranged coordinate arrays.

We propose \emph{ProHider}, a protein-geometry-aware framework that realizes hiding through an asymmetric retrieve--write--read channel. Secret token and pair representations specify the message content, while cover-derived atom features and typed geometric relations define how that content is written into the carrier. \textbf{Geo}metry-Aware Adaptive \textbf{Fusion} (\textbf{Geo-Fusion}) retrieves residue semantics and structural pair relations from the payload. The \textbf{A}tom \textbf{P}erturbation \textbf{Injector} (\textbf{AP-Injector}) then converts this information into cover-conditioned, atom-specific coordinate codes. On the receiver side, an \textbf{A}tomic \textbf{S}ecret \textbf{Revealer} (\textbf{AS-Revealer}) or a residue-level head reconstructs the structural or sequence payload from stego geometry. Across CAMEO~\cite{cameo} and CASP~\cite{casp14,casp15,casp16}, ProHider achieves the best joint operating point among the compared methods and preserves the downstream utility of recovered structures. Our main contributions are:

\begin{itemize}
    \item We formulate protein steganography as a protein-native representation problem for transferring complete backbone or sequence assets through globally cover-like geometry in AI-driven design workflows.
    \item We introduce an asymmetric geometric hiding channel that separates payload retrieval from carrier-conditioned writing: secret token and pair streams encode what must be transmitted, while cover-derived atom features and typed geometric biases determine how the payload is written as backbone residuals and recovered from stego geometry.
    \item We evaluate carrier fidelity, payload recovery, steganalysis, biological semantics, and designability. Experiments show that ProHider consistently improves joint hiding performance across CAMEO~\cite{cameo} and CASP~\cite{casp14,casp15,casp16}.
\end{itemize}

\section{Related Work}
\label{related work}

\noindentparagraph{AI-driven protein design workflows.}
Modern protein design links backbone generation, inverse folding, structure prediction, and computational evaluation into iterative workflows~\cite{RFdiffusion2023, Chroma2023, ProteinMPNN2022, alphafold2, alphafold3, Chen_2026_CVPR, chen2026ofbd}. Backbones and sequences act as intermediate interfaces between models as well as assets exchanged between scientists. Existing research primarily studies the quality and biological utility of these artifacts, while ProHider focuses on how they are represented while moving between stages and authorized participants.

\noindentparagraph{Protein security and privacy.}
Prior work in biomolecular AI has studied secure collaboration~\cite{Hanser2023, Hanser2025, FedLG2026}, privacy-preserving computation~\cite{rieke2020future, sheller2020federated, kaissis2021primia}, release governance~\cite{bloomfield2024ai, baker2024protein, wang2025safeguards}, and protected data sharing~\cite{Senf2021, Voisin2021}. Related efforts span federated molecular discovery and privacy-preserving genomic analysis~\cite{Aherrahrou2024, bonte2017gwas, namazi2025framework, Swaminathan2025}. Protein steganography contributes a representation-level layer for low-visibility transfer of design artifacts within these broader governance mechanisms.

\noindentparagraph{Steganography and watermarking.}
Deep steganography has evolved from image hiding~\cite{Baluja2017, Zhu2018HiDDeN, Zhang2019SteganoGAN, Lu2021ISN, Jing2021HiNet, Mou2023LFVSN} to audio~\cite{Zhuo2024Audio,Li2025CoAS}, physical media~\cite{Tancik2020}, neural scene representations~\cite{li2022steganerf}, and 3D graphics~\cite{gshider, yang2025concealgs, ren2025glitters, Guo2026splats}. These methods establish the general concealment--recovery paradigm, with architectures tailored to the topology and perceptual structure of each carrier and applications in privacy-preserving visual analysis~\cite{stegavar, hidemia, ma2026stegaffd}. Biomolecular watermarking further embeds compact identifiers for protein~\cite{chen2025watermark, foldmark} and molecular objects~\cite{molmark}. Protein steganography introduces a full structural or sequence payload and a backbone carrier governed by residue-pair relations, typed atoms, local geometry, and downstream design utility. ProHider builds on established attention and protein-representation primitives and organizes them as a cover-conditioned geometric channel jointly optimized for low global carrier distortion and full-payload recovery. Appendix~\ref{app:modality-comparison} provides a detailed comparison across modalities.

\begin{figure*}[t]
    \centering
    \includegraphics[width=\textwidth]{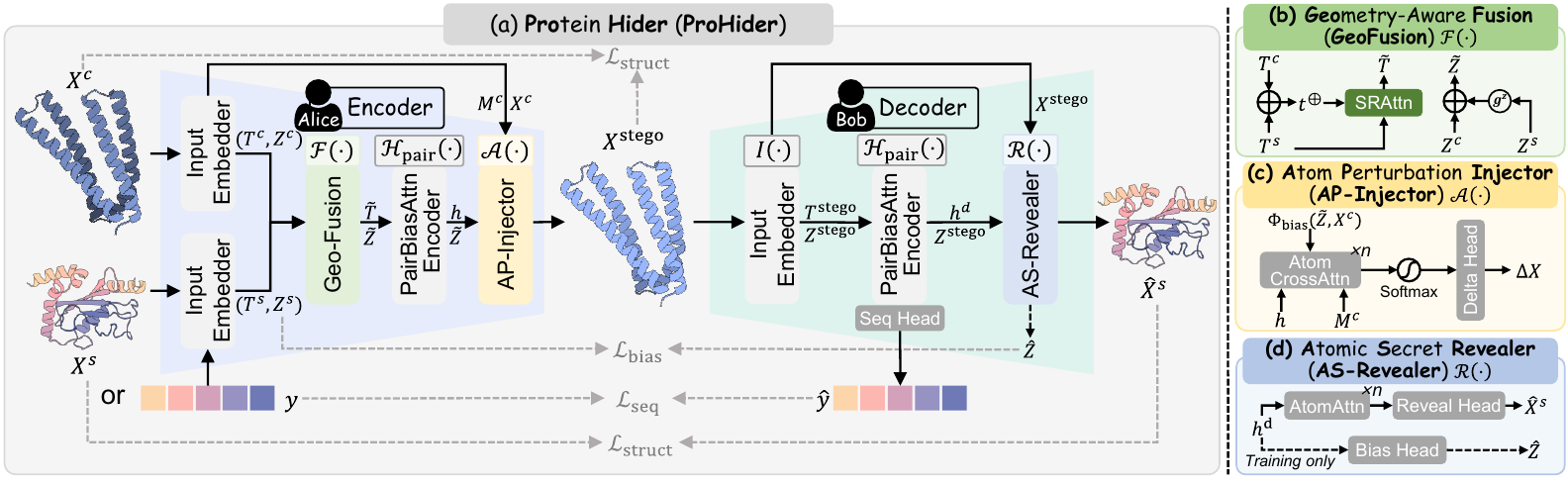}
    \Description{Overview of ProHider with Geo-Fusion, AP-Injector, and AS-Revealer modules for hiding and recovering protein payloads.}
    \vspace{-1.8em}
    \caption{\textbf{(a) Overview of the ProHider framework.}
    \textbf{(b)} Geo-Fusion retrieves secret token semantics and structural pair relations.
    \textbf{(c)} AP-Injector writes the fused payload through cover-conditioned atom-level perturbations.
    \textbf{(d)} AS-Revealer reads the structural payload from stego geometry.}
    \vspace{-0.5em}
    \label{method}
\end{figure*}

\section{Method}
\label{sec:method}

\subsection{Problem Formulation and Threat Model}
\label{sec:problem-threat-model}

\noindentparagraph{Problem formulation and system setting.}
We formulate protein steganography as learning a covert geometric channel over protein backbones. Alice holds a cover backbone $X^c\in\mathbb{R}^{L\times A\times 3}$ with $A=4$ backbone atoms $(N,C_\alpha,C,O)$ per residue and a sensitive payload $s$. The payload can be either a backbone $X^s\in\mathbb{R}^{L\times A\times 3}$ or a discrete amino-acid sequence $y^s\in\{1,\ldots,\mathcal V_{\rm aa}\}^{L}$. She uses the encoder to write the payload into a small perturbation of the cover backbone,
\begingroup
\small
\begin{equation}
\label{eq:system-encode}
X^{\mathrm{stego}} = E_\theta(X^c,s)=X^c+\Delta_\theta(X^c,s),
\end{equation}
\endgroup
producing a stego backbone $X^{\mathrm{stego}}$ that is transmitted through the public channel. Bob, the intended receiver, has access to the trained decoder, which receives only $X^{\mathrm{stego}}$ and reconstructs the hidden payload,
\begingroup
\small
\begin{equation}
\label{eq:system-decode}
\hat{s}=D_\phi(X^{\mathrm{stego}}).
\end{equation}
\endgroup

\vspace{-0.2em}
ProHider parameterizes its channel with an asymmetric retrieve--write--read design. The secret supplies message content through residue-token and residue-pair streams, while the cover supplies the atom-level memory and geometric reference used for writing. Geo-Fusion retrieves payload semantics and injects structural pair relations. AP-Injector then combines payload-conditioned queries, cover-derived atom keys and values, and typed geometric biases to produce atom-specific residual codes. The receiver observes the resulting stego geometry, and pair-level auxiliary supervision encourages its latent representation to retain the relational content required for full-backbone recovery. This coupling creates a high-capacity protein-geometric channel with low carrier distortion.

\noindentparagraph{Adversary model.}
The intended use of ProHider involves protein backbones passing through shared storage, cloud services, or organizational boundaries, where an infrastructure-level observer may inspect the transmitted coordinates without access to the sender’s private pre-embedding cover or the receiver’s decoder. We therefore focus on passive, test-time stego-only observation, which captures representation leakage during routine transfer and staging while separating it from endpoint compromise and active channel manipulation. Eve can access the transmitted backbone coordinates and associated public metadata, knows the task definition and the overall model architecture, and may train a learned steganalyzer using labeled cover--stego examples. Eve is not provided with the paired pre-embedding cover or the trained decoder parameters, and the transmitted representation is not actively modified. We treat the residue count $L$ as public side information: under the equal-length interface, it directly reveals the payload length, so the evaluated objective is concealment of payload content conditional on $L$, rather than payload-length secrecy. Appendix~\ref{app:data-processing} discusses deployment-time cover provisioning that avoids reliance on a publicly retrievable source cover.

\noindentparagraph{Security objective.}
The primary objective is covertness at the backbone level. Let
\begin{equation}
\label{eq:cover-stego-mixture}
Z_b =
\begin{cases}
X^c, & b=0,\\
E_\theta(X^c,s), & b=1,
\end{cases}
\end{equation}
where $b$ is uniformly sampled from $\{0,1\}$. Given a steganalyzer $\mathcal A$ that predicts whether an observed backbone is a cover or a stego sample, we define its distinguishing advantage as
\begin{equation}
\label{eq:detection-advantage}
\mathrm{Adv}_{\mathrm{det}}(\mathcal A)
=
\left|
\Pr[\mathcal A(Z_b)=b]-\frac{1}{2}
\right|.
\end{equation}
ProHider aims to empirically reduce this advantage under the considered learned-steganalysis setting while maintaining carrier fidelity and accurate payload recovery. The evaluated scope covers passive detection of hidden communication; cryptographic payload confidentiality, decoder compromise, and active modification of the transmitted backbone remain responsibilities of complementary protection mechanisms.

\subsection{Input Embedder}

The input embedder maps inputs from different modalities into a shared latent space, allowing the subsequent encoder and decoder to process structural and discrete inputs within the same backbone network. We denote the input representation function as $\mathcal{I}(\cdot)$. For structural inputs, the embedder returns residue-level tokens, residue-pair biases, and atom-level features. For discrete sequences, it returns only residue-level tokens. The unified input mapping is therefore defined as
\vspace{-0.2em}
\begingroup
\small
\begin{equation}
\mathcal{I}(\xi)=
\begin{cases}
(T(\xi), Z(\xi), M(\xi)), & \xi=X\in\mathbb{R}^{L\times A\times 3},\\
(T(\xi), \varnothing, \varnothing), & \xi=y\in [\mathcal V_{\rm aa}]^L.
\end{cases}
\end{equation}
\endgroup
\par\vspace{-0.2em}\noindent
Here, $T\in\mathbb{R}^{L\times d_t}$ is the residue-token representation, $Z\in\mathbb{R}^{L\times L\times d_z}$ is the residue-pair bias, $M\in\mathbb{R}^{L\times A\times d_m}$ is the atom-level feature tensor, and $\mathcal V_{\rm aa}=21$ is the number of discrete amino acid symbols. The structural embedder constructs $(T,Z,M)$ from local backbone coordinates, relative-position embeddings, radial distance features, and atom attention, whereas the discrete embedder combines token embeddings with positional encodings. Inspired by AlphaFold3~\cite{alphafold3}, we use a non-equivariant atom-attention design. Explicit instantiation details of the input embedder are provided in Appendix~\ref{app:input-embedder-details}.

\subsection{Encoder Architecture}

The encoder separates message representation from carrier modification. Applying the shared input mapping $\mathcal{I}(\cdot)$ yields cover token, pair, and atom representations $(T^c,Z^c,M^c)$ together with secret token and pair representations $(T^s,Z^s)$. These two inputs play distinct roles throughout the channel: secret-derived features specify the information to be transmitted, and cover-derived atom features remain the memory against which coordinate changes are written. Geo-Fusion $\mathcal{F}(\cdot)$ first retrieves and organizes the payload into fused token and pair streams $(\tilde T,\tilde Z)$. A pair-bias-aware attention backbone refines the resulting residue features, after which AP-Injector $\mathcal{A}(\cdot)$ writes them as coordinate perturbations $\Delta X$ anchored to the cover. The overall process is
% \vspace{-0.2em}
\begingroup
\small
\begin{gather}
(T^c, Z^c, M^c) = \mathcal{I}(X^c), \qquad (T^s, Z^s, \cdot) = \mathcal{I}(s), \\
(\tilde T, \tilde Z) = \mathcal{F}\!\left((T^c, Z^c), (T^s, Z^s)\right), \qquad
h = \mathcal{H}_{\mathrm{pair}}(\tilde T, \tilde Z), \quad \\
\Delta X = \mathcal{A}(h, X^c, \tilde Z, M^c), \qquad
X^{\mathrm{stego}} = X^c + \Delta X,
\end{gather}
\endgroup
\par\vspace{-0.2em}\noindent
where $\mathcal{H}_{\mathrm{pair}}(\cdot)$ denotes a multi-layer block composed of pair-bias attention layers. Implementation details are provided in Appendix~\ref{app:pair-bias-attn-details}.

\noindentparagraph{Geometry-Aware Adaptive Fusion.}
Geo-Fusion decides what information from the secret should be injected into the cover representation. Residue-level semantics occupy the token stream, while structural payloads additionally contribute pairwise geometric relations. At the token level, Secret Retrieval Attention (SRAttn) adaptively treats hiding as selective secret retrieval rather than unconditional feature mixing. We first compute an additive token mixture $T^{\oplus}=T^c+T^s$ and use it as the query:
% \vspace{-0.2em}
\begingroup
\small
\begin{gather}
Q = W_Q \mathrm{LN}(T^{\oplus}), \qquad
K = W_K \mathrm{LN}(T^s), \qquad
V = W_V \mathrm{LN}(T^s), \notag\\
H^s_{\mathrm{ctx}} = \mathrm{Softmax}\!\left(\frac{QK^\top}{\sqrt{d}}\right)V, \qquad
g^t = \sigma\!\left(W_g\,\mathrm{LN}(T^{\oplus})\right), \notag\\
\tilde T = T^{\oplus} + W_O\!\left(g^t \odot H^s_{\mathrm{ctx}}\right).
\end{gather}
\endgroup
\par\vspace{-0.2em}\noindent
Here, $H^s_{\mathrm{ctx}}$ denotes the aggregated secret context, $\sigma(\cdot)$ is the sigmoid function, $\mathrm{LN}(\cdot)$ is layer normalization, and $\odot$ denotes element-wise multiplication. The gate $g^t$ adaptively controls the strength with which the retrieved secret token context is injected into each residue representation.

For pair-bias information, Geo-Fusion performs fusion only when hiding a structural secret, where a valid $Z^s$ is available. Let $\bar Z^c=\mathrm{LN}(Z^c)$ and $\bar Z^s=\mathrm{LN}(Z^s)$. Analogous to the token branch, Geo-Fusion uses conditional gating to control secret relational geometry injection:
% \vspace{-0.1em}
\begingroup
\small
\begin{gather}
g^z_{ij}
=
\sigma\!\left(
\psi_g\!\left(
[
\bar Z^c_{ij},
\bar Z^s_{ij},
\bar Z^c_{ij}-\bar Z^s_{ij},
\bar Z^c_{ij}\odot\bar Z^s_{ij}
]
\right)
\right), \\
\tilde Z_{ij}=
\begin{cases}
Z^c_{ij}
+
g^z_{ij}\odot \psi_z(\bar Z^s_{ij}),
& Z^s\neq \varnothing,\\
Z^c_{ij},
& Z^s=\varnothing,
\end{cases}
\end{gather}
\endgroup
\par\vspace{-0.1em}\noindent
where $\psi_g(\cdot)$ and $\psi_z(\cdot)$ are lightweight learnable projections. Thus, when hiding a structural secret, the encoder injects both token-level and pair-level secret information; when hiding a sequence secret, it injects only token-level information and keeps the cover pair bias unchanged.

\noindentparagraph{Atom Perturbation Injector.}
After Geo-Fusion and pair-bias attention, AP-Injector translates the residue representation $h$ into the geometric code carried by the cover backbone. Its defining property is carrier-conditioned writing: the fused payload forms the writer queries, cover atoms provide the keys and values, and the attention bias brings secret-conditioned pair information together with cover-relative geometry and typed backbone edges.

We broadcast residue features to the backbone-atom level and combine them with atom-level cover features extracted by the input embedder. Residue-pair biases, relative geometric features, and cover-derived edge-type encodings form a geometry-aware atom bias. Atom-level cross-attention integrates these sources, and a feature-wise modulation gate prepares atom-specific features for coordinate prediction:
\vspace{-0.2em}
\begingroup
\small
\begin{gather}
H^{(0)} = \mathrm{Linear}\!\left(\mathcal{B}(h)\right)+M^c, \qquad
B_{\mathrm{atom}}=\Phi_{\mathrm{bias}}\!\left(\tilde Z, X^c\right), \notag\\
H^{(N)}
=
\mathcal{H}_{\mathrm{atom}}^{\mathrm{cross}}
\!\left(H^{(0)}, M^c, B_{\mathrm{atom}}\right), \qquad
G = \mathrm{Softmax}\!\left(\mathrm{MLP}(H^{(N)})\right), \notag\\
\widehat H = H^{(N)}\odot G, \qquad
\Delta X = \mathrm{MLP}(\widehat H),
\end{gather}
\endgroup
\par\vspace{-0.5em}\noindent
where $\mathcal{B}(\cdot)$ broadcasts each residue feature to its associated backbone atoms, and $M^c$ provides cover-derived atom-level memory. The function $\Phi_{\mathrm{bias}}(\cdot)$ constructs attention biases from the fused residue-pair stream, cover-relative geometry, and typed edge encodings. $\mathcal{H}_{\mathrm{atom}}^{\mathrm{cross}}(\cdot)$ denotes a multi-layer atom-level cross-attention block. The feature-wise softmax gate $G$ modulates the representation presented to the coordinate head. Each predicted offset is consequently conditioned on both the payload and the atom-level carrier context that hosts it. Appendix~\ref{app:api-details} provides the full implementation.

\subsection{Decoder Architecture}

At the authorized endpoint, Bob applies the trained decoder $D_\phi$ to the received stego backbone $X^{\mathrm{stego}}$. Under the adversary model in Section~\ref{sec:problem-threat-model}, Eve can observe the stego coordinates and public metadata, but does not have access to the learned decoder.

The decoder reads the hidden geometric signal from the stego backbone and reconstructs the secret payload. We first apply the same input mapping $\mathcal{I}(\cdot)$ to the stego structure to obtain token and pair-bias representations, and then use the same pair-bias attention blocks as in the encoder to refine token features. For structural secrets, AS-Revealer predicts atom-level coordinates; for sequence secrets, the sequence head decodes residue identities from the stego-induced latent representation:
% \vspace{-0.2em}
\begingroup
\small
\begin{gather}
(T^{\mathrm{stego}}, Z^{\mathrm{stego}}, M^{\mathrm{stego}}) = \mathcal{I}(X^{\mathrm{stego}}), \qquad
h^{d} = \mathcal{H}_{\mathrm{pair}}(T^{\mathrm{stego}}, Z^{\mathrm{stego}}), \\
\hat s=
\begin{cases}
\mathcal{R}(h^{d}, X^{\mathrm{stego}}, Z^{\mathrm{stego}}), &  s=X^s\in\mathbb{R}^{L\times A\times 3},\\
\mathcal{S}(h^{d}), & s=y\in [\mathcal V_{\rm aa}]^L.
\end{cases}
\end{gather}
\endgroup
\par\vspace{-0.2em}\noindent
Here, $\mathcal{R}(\cdot)$ is the Atomic Secret Revealer (AS-Revealer), and $\mathcal{S}(\cdot)$ is the discrete prediction head composed of $\mathrm{LN}(\cdot)$ and $\mathrm{MLP}(\cdot)$. AS-Revealer also includes an auxiliary pair-bias recovery head $\mathcal{P}(\cdot)$ that reconstructs the secret pair representation from the decoder features:
\vspace{-0.2em}
% \begingroup
% \small
\begin{equation}
\widehat Z^s=\mathcal{P}(h^{d}).
\end{equation}
% \endgroup
\par\vspace{-0.2em}\noindent
Detailed implementations of $\mathcal{R}(\cdot)$, $\mathcal{S}(\cdot)$, and $\mathcal{P}(\cdot)$ are provided in Appendix~\ref{app:decoder-details}.

\subsection{Training Objective}

The training objective of ProHider consists of two main components: the concealment loss and the recovery loss. The concealment loss encourages the stego structure to remain close to the cover structure, while the recovery loss ensures that the hidden information can be accurately extracted from the stego structure. Formally, the overall training objective is defined as
% \vspace{-0.2em}
% \begingroup
% \small
\begin{equation}
\min_{\theta,\phi}
\mathbb{E}_{(X^c,s)}
\left[\mathcal{L}_{\mathrm{con}}(X^{\mathrm{stego}},X^c) + \mathcal{L}_{\mathrm{rec}}(\hat{s},s)\right].
\end{equation}
% \endgroup
\par\vspace{-0.5em}\noindent

Both concealment and structural recovery use the same structural loss, which combines an atom-level coordinate term with a local bond-preservation term. For a target backbone $X$ and a predicted backbone $\widehat X$, we define
\vspace{-0.2em}
\begingroup
\small
\begin{equation}
\begin{aligned}
\mathcal{L}_{\mathrm{struct}}(X,\widehat X)
&=
\frac{1}{LA}\sum_{i=1}^{L}\sum_{a=1}^{A}\|X_{i,a} - \widehat X_{i,a}\|_2^2
\\
&\quad + \frac{1}{|\mathcal{E}_{\mathrm{bb}}|}
\sum_{(u,v)\in\mathcal{E}_{\mathrm{bb}}}
\bigl\|(\widehat X_v-\widehat X_u) - (X_v-X_u)\bigr\|_1 .
\end{aligned}
\end{equation}
\endgroup
\par\vspace{-0.2em}\noindent
where $\mathcal{E}_{\mathrm{bb}}$ denotes the set of local backbone bonds used in the bond loss. An $\ell_1$ loss on bond vectors preserves directional information that is absent from an $\ell_2$ loss on scalar distances, providing a stricter local-geometry constraint.

Since the stego backbone is generated as a residual perturbation of the cover backbone, the concealment term can be computed without rigid alignment:
\vspace{-0.2em}
% \begingroup
% \small
\begin{equation}
\mathcal{L}_{\mathrm{con}}
=
\mathcal{L}_{\mathrm{struct}}(X^c,X^{\mathrm{stego}}).
\end{equation}
% \endgroup
\par\vspace{-0.2em}\noindent
For structural secrets, since structural recovery is invariant to global rigid transformations, the recovered backbone is first aligned to the secret backbone using the Kabsch operator. In addition, to assist the extraction of local geometric information, we use mean squared error to provide extra supervision for the output of the auxiliary pair-bias head:
\vspace{-0.2em}
\begingroup
\small
\begin{gather}
\mathcal{L}_{\mathrm{rec}}^{\mathrm{struct}}
=
\mathcal{L}_{\mathrm{struct}}\!\left(
X^s,
\operatorname{Kabsch}(\widehat X^s,X^s)
\right)
+
\frac{1}{L^2}\sum_{i,j}
\|
\widehat Z^s_{ij}
-
Z^s_{ij}
\|_2^2.
\end{gather}
\endgroup
\par\vspace{-0.4em}\noindent
For discrete sequence secrets, the decoder is trained with token-level cross-entropy:
\vspace{-0.2em}
% \begingroup
% \small
\begin{equation}
\mathcal L_{\rm rec}^{\rm seq}
=
-\frac1L\sum_{i=1}^{L}\log \hat y_{i,y_i^s},
\qquad \hat y_i=\mathcal{S}(h_i^d).
\end{equation}
% \endgroup
\par\vspace{-0.5em}\noindent
Therefore, the final recovery objective is
\vspace{-0.2em}
% \begingroup
% \small
\begin{equation}
\mathcal{L}_{\mathrm{rec}}
=
\begin{cases}
\mathcal{L}_{\mathrm{rec}}^{\mathrm{struct}},
& s=X^s\in\mathbb{R}^{L\times A\times 3},\\
\mathcal{L}_{\mathrm{rec}}^{\mathrm{seq}},
& s=y\in [\mathcal V_{\rm aa}]^L.
\end{cases}
\end{equation}
% \endgroup
\par\vspace{-0.5em}\noindent

\begin{table*}[t]
\centering
\caption{Results for structure hiding. The top panel reports the fidelity between cover and stego structures, and the bottom panel reports secret recovery quality. Best and second-best results in each column are shown in bold and underlined, respectively.}
\vspace{-0.5em}
\label{tab:struct-results}
% \small
\setlength{\tabcolsep}{4pt}
\renewcommand{\arraystretch}{1.0}
\resizebox{0.94\textwidth}{!}{%
\begin{tabular}{clcccccccccc}
\toprule
\multirow{8}{*}{\rotatebox[origin=c]{90}{\textbf{Cover/Stego}}}
& \multirow{2}{*}{\raisebox{-0.8ex}{Method}} & \multicolumn{2}{c}{CAMEO~\cite{cameo}} & \multicolumn{2}{c}{CASP14~\cite{casp14}} & \multicolumn{2}{c}{CASP15~\cite{casp15}} & \multicolumn{2}{c}{CASP16~\cite{casp16}} & \multicolumn{2}{c}{Avg} \\
\cmidrule(lr){3-4}\cmidrule(lr){5-6}\cmidrule(lr){7-8}\cmidrule(lr){9-10}\cmidrule(lr){11-12}
& & RMSD$\downarrow$ & TM-score$\uparrow$ & RMSD$\downarrow$ & TM-score$\uparrow$ & RMSD$\downarrow$ & TM-score$\uparrow$ & RMSD$\downarrow$ & TM-score$\uparrow$ & RMSD$\downarrow$ & TM-score$\uparrow$ \\
\cmidrule(lr){2-12}
& HiDDeN~\cite{Zhu2018HiDDeN} & 1.2650 & 0.9384 & 1.7292 & 0.8903 & 1.2622 & 0.9114 & 1.9645 & 0.8939 & 1.5552 & 0.9085 \\
& Weng~\cite{weng} & 0.8420 & 0.9643 & 0.8984 & 0.9697 & 1.4276 & 0.9196 & 1.1931 & 0.9530 & 1.0903 & 0.9517 \\
& Baluja~\cite{Baluja2017} & \underline{0.7885} & \underline{0.9734} & \underline{0.6988} & \underline{0.9754} & 1.3801 & 0.9056 & 1.7314 & 0.9275 & 1.1497 & 0.9455 \\
& FoldMark~\cite{foldmark} & 0.9282 & 0.9572 & 0.9192 & 0.9496 & 0.9295 & 0.9347 & 0.9430 & 0.9711 & 0.9299 & 0.9531 \\
& MolMark~\cite{molmark} & 0.7889 & 0.9714 & 0.8909 & 0.9653 & \underline{0.7121} & \underline{0.9712} & \underline{0.7655} & \underline{0.9776} & \underline{0.7894} & \underline{0.9714} \\
&\cellcolor{gray!15}ProHider (Ours) &\cellcolor{gray!15}\textbf{0.3452} &\cellcolor{gray!15}\textbf{0.9943} &\cellcolor{gray!15}\textbf{0.2548} & \cellcolor{gray!15}\textbf{0.9899} &\cellcolor{gray!15}\textbf{0.3350} &\cellcolor{gray!15}\textbf{0.9952} &\cellcolor{gray!15}\textbf{0.3467} & \cellcolor{gray!15}\textbf{0.9925} &\cellcolor{gray!15}\textbf{0.3204} &\cellcolor{gray!15}\textbf{0.9930} \\
\cmidrule{1-12}
\multirow{8}{*}{\rotatebox[origin=c]{90}{\textbf{Secret/Recovery}}}
& \multirow{2}{*}{\raisebox{-0.8ex}{Method}} & \multicolumn{2}{c}{CAMEO~\cite{cameo}} & \multicolumn{2}{c}{CASP14~\cite{casp14}} & \multicolumn{2}{c}{CASP15~\cite{casp15}} & \multicolumn{2}{c}{CASP16~\cite{casp16}} & \multicolumn{2}{c}{Avg} \\
\cmidrule(lr){3-4}\cmidrule(lr){5-6}\cmidrule(lr){7-8}\cmidrule(lr){9-10}\cmidrule(lr){11-12}
& & RMSD$\downarrow$ & TM-score$\uparrow$ & RMSD$\downarrow$ & TM-score$\uparrow$ & RMSD$\downarrow$ & TM-score$\uparrow$ & RMSD$\downarrow$ & TM-score$\uparrow$ & RMSD$\downarrow$ & TM-score$\uparrow$ \\
\cmidrule(lr){2-12}
& HiDDeN~\cite{Zhu2018HiDDeN} & 3.1371 & 0.7362 & 4.7521 & 0.6234 & 3.0257 & 0.6780 & 3.5001 & 0.7505 & 3.6037 & 0.6970 \\
& Weng~\cite{weng} & 1.5169 & 0.9032 & 1.8364 & 0.8882 & 4.4266 & 0.7134 & 3.6575 & 0.7972 & 2.8594 & 0.8253 \\
& Baluja~\cite{Baluja2017} & \underline{1.2415} & \underline{0.9327} & 1.1015 & \underline{0.9410} & 2.3938 & 0.8191 & 3.1615 & \underline{0.8481} & 1.9746 & \underline{0.8852} \\
& FoldMark~\cite{foldmark} & 17.0729 & 0.1820 & 15.4401 & 0.1786 & 20.7873 & 0.1400 & 25.8195 & 0.1321 & 19.7799 & 0.1582 \\
& MolMark~\cite{molmark} & 1.4095 & 0.9108 & \underline{1.0811} & 0.9409 & \underline{1.4170} & \underline{0.8961} & \underline{2.9863} & 0.7511 & \underline{1.7235} & 0.8747 \\
&\cellcolor{gray!15}ProHider (Ours) &\cellcolor{gray!15}\textbf{0.9226} &\cellcolor{gray!15}\textbf{0.9635} &\cellcolor{gray!15}\textbf{0.7141} & \cellcolor{gray!15}\textbf{0.9602} &\cellcolor{gray!15}\textbf{0.8941} &\cellcolor{gray!15}\textbf{0.9722} &\cellcolor{gray!15}\textbf{1.0922} & \cellcolor{gray!15}\textbf{0.9404} &\cellcolor{gray!15}\textbf{0.9057} &\cellcolor{gray!15}\textbf{0.9591} \\
\bottomrule
\end{tabular}%
}
\vspace{-0.8em}
\end{table*}

\begin{figure*}[t]
    \centering
    \includegraphics[width=0.94\textwidth]{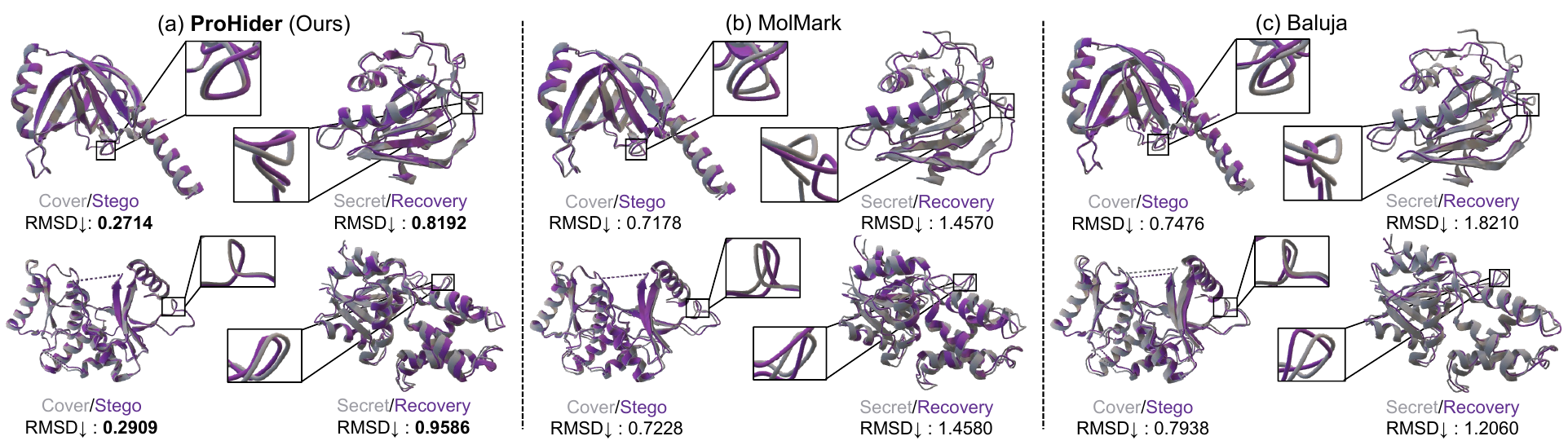}
    \Description{Qualitative visual comparison of cover, stego, secret, and recovered protein structures for different hiding baselines and ProHider.}
    \vspace{-1.2em}
    \caption{\textbf{Qualitative comparison of structure hiding results.} ProHider preserves the cover backbone while recovering the hidden backbone more faithfully than information-hiding baselines.}
    \vspace{-0.5em}
    \label{fig:vis-comparison}
\end{figure*}

\section{Experiments}
\label{experiments}

\subsection{Implementation Details}

\noindentparagraph{Dataset Preparation.}
We train ProHider on the common PDB dataset~\cite{PDB} preprocessed following FrameFlow~\cite{frameflow}. For evaluation, we use four standard protein structure benchmarks: CAMEO~\cite{cameo}, CASP14~\cite{casp14}, CASP15~\cite{casp15}, and CASP16~\cite{casp16}. We center the cover, secret, and stego structures and apply independent random rotations during training to improve rotational robustness. For controlled benchmarking, we preferentially pair cover and secret proteins with identical lengths; an unavailable exact match triggers a crop from a longer cover. Appendix~\ref{app:data-processing} details this experimental pairing protocol and deployment-time cover provisioning.

\noindentparagraph{Baselines.}
We organize the baselines into two complementary groups. HiDDeN~\cite{Zhu2018HiDDeN}, Baluja~\cite{Baluja2017}, and Weng~\cite{weng} are direct-transfer controls: their convolutional hiding mechanisms are retained while tensor layouts and output heads are adapted to protein coordinates. They measure how multimedia steganography transfers to a backbone representation without an explicit protein-relational channel. FoldMark~\cite{foldmark} and MolMark~\cite{molmark} provide geometry-aware biomolecular controls. For FoldMark, we use only the encoder--decoder architecture from its first training stage and exclude its second-stage fine-tuning of the generative model. The FoldMark adaptation combines protein node and pair representations with an IPA-based rigid-frame writer and a symmetric IPA decoder, providing a direct test of a strong protein geometry backbone under the full-payload hiding objective. All methods use the same cover--secret pairing, masking, losses, and evaluation metrics. Existing 3D steganography methods~\cite{li2022steganerf, yang2025concealgs, gshider} cannot be adapted as protein baselines by merely changing input and output dimensions, because they rely on modality-specific Gaussian attributes, neural-field parameters, and rendering operations. 

\noindentparagraph{Metrics.}
We evaluate structure hiding from two perspectives: carrier fidelity and payload recovery. Carrier fidelity is measured by RMSD$\downarrow$ and TM-score$\uparrow$ between the cover and stego backbones, while payload recovery is measured by the same metrics between the secret and recovered backbones. RMSD captures coordinate-level deviation after alignment, with lower values being better, whereas TM-score captures global fold similarity, with higher values being better. For sequence hiding, we report residue-level recovery accuracy$\uparrow$. For the AlphaFold3-based designability analysis, we further use lDDT$\uparrow$ to measure local structural agreement between refolded structures and the corresponding reference backbones, where higher scores indicate better preservation of local geometry.

\subsection{Concealment–Recovery Performance}

\noindentparagraph{Structure-in-Structure.}

Table~\ref{tab:struct-results} shows that ProHider attains the best joint operating point for carrier fidelity and structural recovery. Its average cover--stego RMSD is $0.3204$ with a TM-score of $0.9930$, while the recovered payload reaches an average RMSD of $0.9057$ and TM-score of $0.9591$. MolMark~\cite{molmark} is the strongest comparator by average RMSD, with cover--stego and secret--recovery values of $0.7894$ and $1.7235$. ProHider reduces these errors by $59.4\%$ and $47.4\%$, respectively. Both sides of the channel improve simultaneously, showing that recovery quality is achieved together with lower carrier distortion. Figure~\ref{fig:vis-comparison} provides qualitative examples.

The geometry-aware controls clarify where this advantage arises. The FoldMark~\cite{foldmark} adaptation attains moderate carrier fidelity, yet its average structural recovery RMSD is $19.7799$ with a TM-score of $0.1582$. Its protein embeddings, IPA~\cite{alphafold2} writer, and symmetric IPA decoder provide strong geometric processing, while the original watermarking design targets compact identifiers. Under the controlled full-payload adaptation, the resulting channel has insufficient capacity and invertibility for whole-backbone reconstruction. MolMark~\cite{molmark} benefits from protein node and edge context and is substantially more competitive, although its dense convolutional/MDS channel lacks the separate token, pair, and typed-atom pathways used by ProHider. The comparison therefore extends beyond the modality gap of the multimedia controls.

\vspace{-0.2em}
\noindentparagraph{Sequence-in-Structure.}

Table~\ref{tab:sequence-results} provides a useful boundary case. Weng already recovers the position-aligned discrete payload with $99.54\%$ accuracy, showing that a generic convolutional channel can transmit residue symbols effectively. ProHider raises accuracy to $99.75\%$ while reducing average cover--stego RMSD from $0.2461$ to $0.1060$. FoldMark~\cite{foldmark} also achieves reliable recovery, with $98.72\%$ accuracy, but uses substantially larger carrier perturbations with an RMSD of $0.8381$. The principal gain on this task is therefore distortion efficiency. Together with the much larger structure-hiding gap, these results locate the protein-specific challenge in transmitting continuous relational geometry under a small perturbation budget.

\begin{table*}[t]
\centering
\caption{Results for sequence hiding. RMSD measures structural distortion between the cover and stego proteins, while Acc measures secret sequence recovery accuracy.}
\vspace{-0.7em}
\label{tab:sequence-results}
\scriptsize
\setlength{\tabcolsep}{4pt}
\renewcommand{\arraystretch}{0.88}
\scalebox{1.093}[1]{%
\resizebox{0.9\textwidth}{!}{%
\begin{tabular}{lcccccccccc}
\toprule
\multirow{2}{*}{\raisebox{-0.8ex}{Method}} & \multicolumn{2}{c}{CAMEO~\cite{cameo}} & \multicolumn{2}{c}{CASP14~\cite{casp14}} & \multicolumn{2}{c}{CASP15~\cite{casp15}} & \multicolumn{2}{c}{CASP16~\cite{casp16}} & \multicolumn{2}{c}{Avg} \\
\cmidrule(lr){2-3}\cmidrule(lr){4-5}\cmidrule(lr){6-7}\cmidrule(lr){8-9}\cmidrule(lr){10-11}
& RMSD$\downarrow$ & Acc$\uparrow$ & RMSD$\downarrow$ & Acc$\uparrow$ & RMSD$\downarrow$ & Acc$\uparrow$ & RMSD$\downarrow$ & Acc$\uparrow$ & RMSD$\downarrow$ & Acc$\uparrow$ \\
\midrule
HiDDeN~\cite{Zhu2018HiDDeN} & 2.2335 & 30.19 & 2.1327 & 33.57 & 2.115 & 30.69 & 2.8474 & 28.89 & 2.3321 & 30.84 \\
Weng~\cite{weng} & \underline{0.2428} & 99.52 & \underline{0.2371} & \underline{99.29} & \underline{0.2385} & \textbf{100.00} & \underline{0.2658} & \underline{99.34} & \underline{0.2461} & \underline{99.54} \\
Baluja~\cite{Baluja2017} & 0.3854 & 98.64 & 0.3672 & 98.10 & 0.3881 & 99.27 & 0.3821 & 96.88 & 0.3807 & 98.22 \\
FoldMark~\cite{foldmark} & 0.8350 & \textbf{99.89} & 0.8366 & \textbf{100.00} & 0.8144 & 99.09 & 0.8664 & 95.91 & 0.8381 & 98.72 \\
MolMark~\cite{molmark} & 0.2601 & 99.42 & 0.3430 & 96.42 & 0.2547 & \underline{99.83} & 0.2715 & 98.55 & 0.2823 & 98.56 \\
\rowcolor{gray!15}
ProHider (Ours) &\textbf{0.1018} & \underline{99.59} & \textbf{0.1070} & \textbf{100.00} & \textbf{0.1090} & \textbf{100.00} & \textbf{0.1061} & \textbf{99.39} & \textbf{0.1060} & \textbf{99.75} \\
\bottomrule
\end{tabular}%
}
}
\end{table*}

\begin{table*}[t]
\centering
\begin{minipage}[t]{0.40\textwidth}
\centering
\caption{Ablation studies on token fusion strategies. Avg performance on all four datasets is reported.}
\vspace{-0.7em}
\label{tab:fusion-comparison}
\scriptsize
\setlength{\tabcolsep}{2.2pt}
\renewcommand{\arraystretch}{0.86}
\resizebox{0.95\linewidth}{!}{%
\begin{tabular}{llccc}
\toprule
\multirow{2}{*}{\raisebox{-0.8ex}{Setting}} & \multirow{2}{*}{\raisebox{-0.8ex}{Metric}} & \multicolumn{3}{c}{Variant} \\
\cmidrule(lr){3-5}
& & Add & Concat & SRAttn \\
\midrule
\multirow{2}{*}{Cover/Stego}
& RMSD$\downarrow$ & \underline{0.4428} & 0.4461 & \textbf{0.3204} \\
& TM$\uparrow$ & 0.9829 & \underline{0.9913} & \textbf{0.9930} \\
\midrule
\multirow{2}{*}{Secret/Recovery}
& RMSD$\downarrow$ & \underline{1.2572} & 1.3482 & \textbf{0.9057} \\
& TM$\uparrow$ & 0.9073 & \underline{0.9350} & \textbf{0.9591} \\
\bottomrule
\end{tabular}
}
\end{minipage}
\hfill
\begin{minipage}[t]{0.54\textwidth}
\centering
\caption{Ablation results for key ProHider channel components on averaged structure-hiding. ``SA writer'' replaces AP-Injector with a self-attention writer. Full results are reported in Appendix~\ref{app:ablation-full}.}
\vspace{-0.7em}
\label{tab:ablation-studies}
\scriptsize
\setlength{\tabcolsep}{2pt}
\renewcommand{\arraystretch}{0.86}
\resizebox{\linewidth}{!}{%
\begin{tabular}{llccccc}
\toprule
\multirow{2}{*}{\raisebox{-0.8ex}{Setting}} & \multirow{2}{*}{\raisebox{-0.8ex}{Metric}} & \multicolumn{5}{c}{Variant} \\
\cmidrule(lr){3-7}
& & SA writer & w/o pair fusion & w/o pair head & w/o bond & Full \\
\midrule
\multirow{2}{*}{Cover/Stego} 
& RMSD$\downarrow$ & 0.4383 & \textbf{0.2518} & \underline{0.3104} & 0.4115 & 0.3204 \\
& TM$\uparrow$ & 0.9823 & \textbf{0.9968} & \underline{0.9930} & 0.9904 & \underline{0.9930} \\
\midrule
\multirow{2}{*}{Secret/Recovery} 
& RMSD$\downarrow$ & 1.6724 & 1.1577 & \underline{0.9809} & 1.1884 & \textbf{0.9057} \\
& TM$\uparrow$ & 0.8568 & \underline{0.9447} & 0.9420 & 0.9432 & \textbf{0.9591} \\
\bottomrule
\end{tabular}%
}
\end{minipage}
\vspace{-0.8em}
\end{table*}

\subsection{Ablation Studies}

\vspace{-0.15em}
\noindentparagraph{Payload Retrieval.}
Table~\ref{tab:fusion-comparison} compares SRAttn with unconditional addition and concatenation. SRAttn lowers average cover--stego RMSD from $0.4428$ and $0.4461$ to $0.3204$, while reducing recovery RMSD from $1.2572$ and $1.3482$ to $0.9057$. Conditioning secret retrieval on the joint cover--secret state therefore improves both sides of the hiding channel.

\vspace{-0.15em}
\noindentparagraph{Relational Payload Channel.}
As shown in Table~\ref{tab:ablation-studies}, removing \textbf{secret-pair fusion} reduces average cover--stego RMSD from $0.3204$ to $0.2518$, but increases secret--recovery RMSD from $0.9057$ to $1.1577$. The pair stream thus contributes structural capacity with a measurable distortion cost: carrying nonlocal relations requires a controlled increase in perturbation and enables substantially more faithful full-backbone recovery.

\vspace{-0.15em}
\noindentparagraph{Carrier-Conditioned Writing.}
Replacing \textbf{AP-Injector} with the tested self-attention writer has the largest effect among the architectural variants. Average cover--stego RMSD rises from $0.3204$ to $0.4383$, and secret--recovery RMSD rises from $0.9057$ to $1.6724$ (Table~\ref{tab:ablation-studies}). The secret representations remain available in both settings, so this gap identifies cover-conditioned atom-level writing as the central mechanism for turning those representations into an efficient geometric code.

\vspace{-0.15em}
\noindentparagraph{Relational Readout.}
Removing the \textbf{pair-recovery head} changes average cover--stego RMSD only slightly, from $0.3204$ to $0.3104$, while recovery RMSD increases to $0.9809$ (Table~\ref{tab:ablation-studies}). Relational supervision therefore helps the decoder read the structural content injected through the sender-side pair stream.

\vspace{-0.15em}
\noindentparagraph{Geometry Stabilization.}
Removing the \textbf{bond loss} degrades both channel endpoints: average cover--stego RMSD increases from $0.3204$ to $0.4115$, and secret--recovery RMSD rises from $0.9057$ to $1.1884$ (Table~\ref{tab:ablation-studies}). Directional bond supervision helps organize the coordinate code around backbone connectivity and improves the stability of the recovered structure. Together, the ablations trace the full retrieve--relate--write--read path and locate ProHider's gains in the construction of the geometric channel.

\begin{figure}[t]
    % \vspace{-0.3em}
    \centering
    \includegraphics[width=0.78\columnwidth]{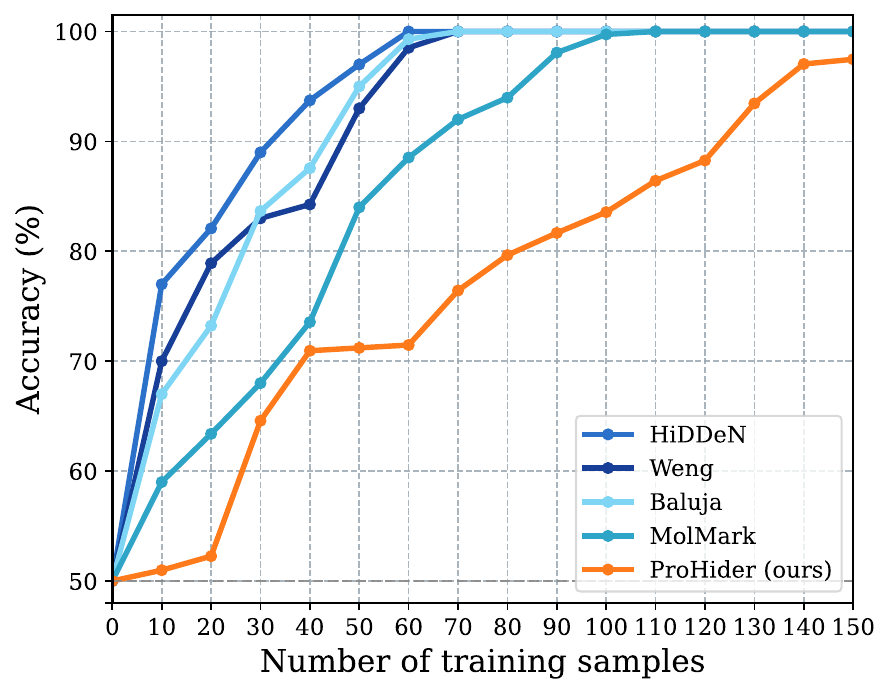}
    \Description{Steganalysis detection accuracy curves for ProHider and baseline methods as the number of training pairs increases.}
    \vspace{-1.0em}
    \caption{\textbf{Steganalysis with a GVP-GNN binary classifier.}
    Acc closer to $50\%$ indicates stronger resistance to steganalysis.}
    \vspace{-1.0em}
    \label{fig:steganalysis}
    % \vspace{-0.6em}
\end{figure}

\begin{figure*}[t]
    \centering
    \begin{minipage}[t]{0.245\textwidth}
        \centering
        \includegraphics[width=\textwidth]{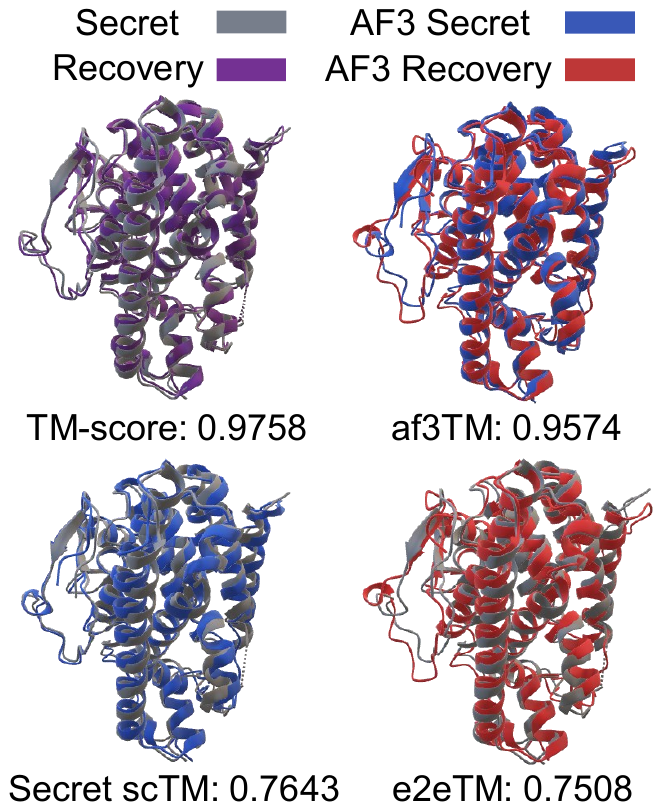}
        \Description{Representative structural alignment used for AlphaFold3-based designability evaluation.}
    \end{minipage}%
    \hspace{0.01\textwidth}%
    \begin{minipage}[t]{0.685\textwidth}
        \centering
        \includegraphics[width=\textwidth]{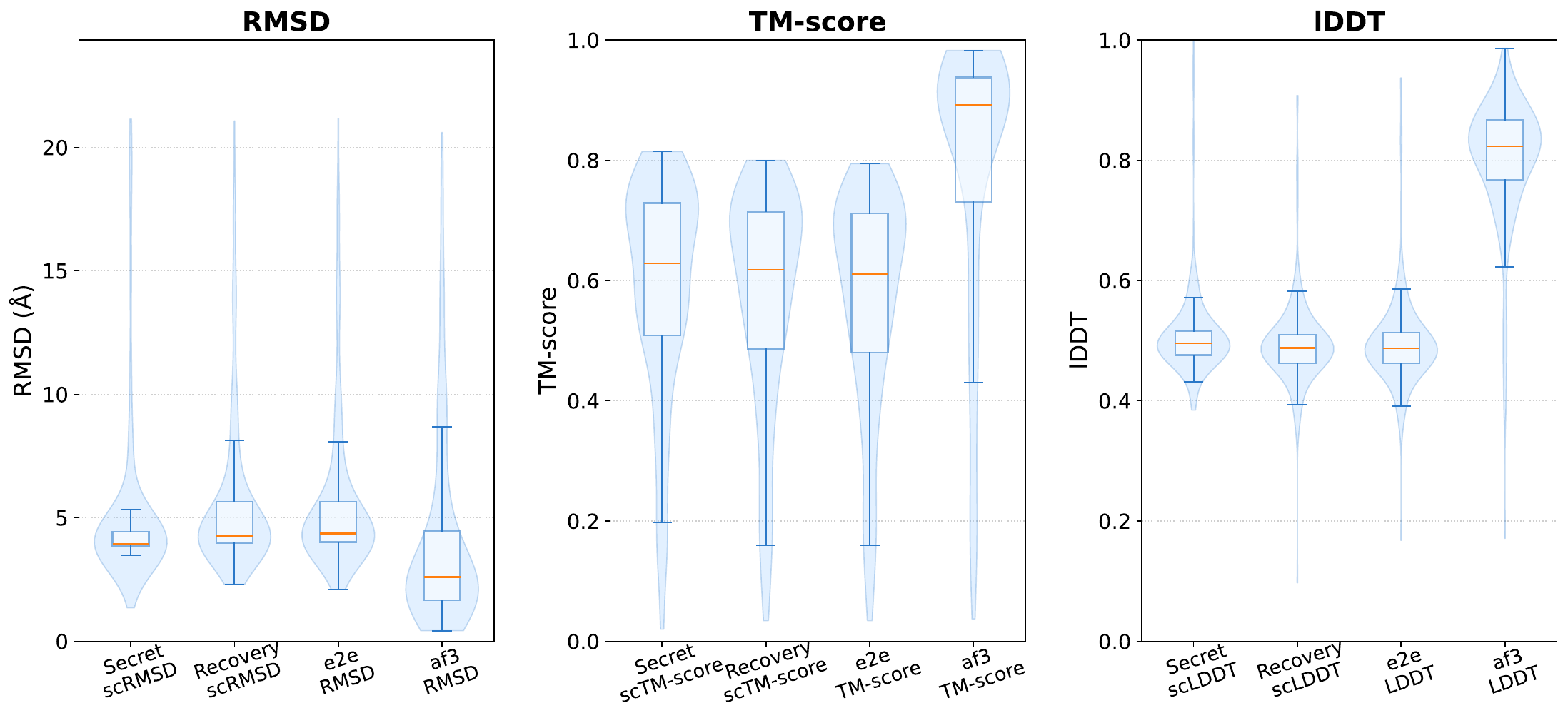}
        \Description{Distribution plots of RMSD, TM-score, and lDDT for inverse-folding and refolding evaluations.}
    \end{minipage}
    \vspace{-1.0em}
    \caption{\textbf{Evaluating designability preservation by inverse folding and refolding.}
    For each original secret backbone $X^s$ and its recovered structure $\hat{X}^s$, we use ProteinMPNN~\cite{ProteinMPNN2022} to design sequences and AlphaFold3 (AF3)~\cite{alphafold3} to predict the corresponding folded structures, yielding $Y^s=\mathrm{AF3}(\mathrm{ProteinMPNN}(X^s))$ and $Y^r=\mathrm{AF3}(\mathrm{ProteinMPNN}(\hat{X}^s))$. The left panel shows a representative structural alignment. Direct TM-score denotes $\mathrm{TM}(X^s,\hat{X}^s)$, af3TM denotes the similarity between the two AF3-predicted structures $\mathrm{TM}(Y^s,Y^r)$, Secret scTM denotes the self-consistency of the original secret $\mathrm{TM}(X^s,Y^s)$, and e2eTM denotes the end-to-end consistency between the original secret and the structure predicted from the recovered backbone, $\mathrm{TM}(X^s,Y^r)$. The right panel reports the distributions of RMSD, TM-score, and lDDT on CAMEO~\cite{cameo}.}
    \vspace{-0.8em}
    \label{fig:af3-analysis}
\end{figure*}

\subsection{Steganographic Analysis}

We further evaluate whether stego backbones can be detected by a learned steganalyzer. Specifically, we train a GVP-GNN~\cite{jing2021learning} binary classifier to distinguish cover backbones from stego backbones generated by each method. Following the image steganalysis protocol~\cite{weng,Jing2021HiNet}, we vary the number of training cover/stego pairs and measure detection accuracy on CAMEO~\cite{cameo}. Since random guessing corresponds to 50\% accuracy, lower detection accuracy indicates stronger anti-steganalysis abil

As shown in Figure~\ref{fig:steganalysis}, ProHider consistently achieves the lowest detection accuracy among the compared methods under the same steganalyzer training budget. Baseline methods reach high detection accuracy with relatively few labeled cover--stego pairs, whereas the accuracy curve for ProHider increases substantially more slowly. These results indicate that ProHider requires more labeled supervision for steganalysis and provides the strongest anti-steganalysis ability among the compared methods.

\subsection{Payload Biological Semantic Preservation}

To assess whether recovered structures remain useful design targets, we perform an inverse-folding-and-refolding analysis. We use both the original secret backbone and the recovered backbone as targets for ProteinMPNN~\cite{ProteinMPNN2022}, and then refold the designed sequences with AlphaFold3~\cite{alphafold3}. This protocol evaluates recovery beyond direct coordinate similarity: a recovered backbone is useful only if it continues to support sequence design and if the resulting sequences return to the intended fold under an independent structure predictor.

The resulting comparisons probe complementary aspects of design preservation. Secret and Recovery self-consistency provide reference levels for the intrinsic behavior of the ProteinMPNN--AlphaFold3 pipeline. The e2e comparison tests whether recovery errors are amplified across the complete hide--recover--design--refold path and redirect the output away from the original secret fold. AF3 consistency tests whether the secret and recovered backbones remain similar computational design targets by asking whether independently designed sequences lead to similar predicted folds.

As shown in Figure~\ref{fig:af3-analysis}, Recovery self-consistency remains close to Secret self-consistency in RMSD, TM-score, and lDDT, indicating that the recovered backbones remain effective targets under the same ProteinMPNN--AlphaFold3 pipeline. The e2e distributions are also close to the self-consistency references, suggesting that recovery errors are not substantially amplified by inverse folding and refolding. Moreover, the particularly strong AF3 consistency shows that the secret and recovered backbones guide independently designed sequences toward highly similar predicted structures. These results support that ProHider preserves not only the geometry of the structural payload, but also its fold-level design intent and utility under the evaluated computational protein-design workflow.

\section{Conclusion}
\label{conclusion}

In this work, we introduced protein steganography as a protein-native representation primitive for design assets moving through AI-driven biomolecular workflows. ProHider realizes this capability with an asymmetric geometric channel: token and pair streams retrieve the payload, cover-derived atom context guides coordinate writing, and modality-specific heads recover a backbone or sequence from stego geometry. Across CAMEO~\cite{cameo} and CASP~\cite{casp14,casp15,casp16}, this retrieve--write--read mechanism achieves the best joint carrier-fidelity and payload-recovery operating point among the compared multimedia and biomolecular methods. Inverse-folding, AlphaFold3 refolding, and downstream semantic analyses further show that the recovered backbones retain fold-level design intent and computational utility. ProHider thereby provides an initial foundation for low-visibility exchange of complete protein design artifacts across models, infrastructure, and scientific collaborators.

\vspace{-0.5em}

\section{Limitations and Ethical Considerations}
The current framework still operates at the backbone level. Therefore, an important direction for future work is to extend ProHider to full-atom protein representations.

Protein steganography is also dual-use and should be restricted to authorized, consensual settings. It must not conceal restricted designs or bypass institutional review, access control, export control, or biosecurity screening.

\section{Generative AI Usage}
We used generative AI tools only to assist with grammar checking and language polishing of the manuscript. These tools did not contribute to the method design, model innovation, experimental analysis, or scientific conclusions.

\begingroup
\small
% \nocite{*}
\bibliographystyle{ACM-Reference-Format}
\bibliography{prohider_references}


\begin{thebibliography}{55}

%%% the Web address.

\ifx \showCODEN    \undefined \def \showCODEN     #1{\unskip}     \fi
\ifx \showISBNx    \undefined \def \showISBNx     #1{\unskip}     \fi
\ifx \showISBNxiii \undefined \def \showISBNxiii  #1{\unskip}     \fi
\ifx \showISSN     \undefined \def \showISSN      #1{\unskip}     \fi
\ifx \showLCCN     \undefined \def \showLCCN      #1{\unskip}     \fi
\ifx \shownote     \undefined \def \shownote      #1{#1}          \fi
\ifx \showarticletitle \undefined \def \showarticletitle #1{#1}   \fi
\ifx \showURL      \undefined \def \showURL       {\relax}        \fi
% invisible to TeX
\providecommand\bibfield[2]{#2}
\providecommand\bibinfo[2]{#2}
\providecommand\natexlab[1]{#1}
\providecommand\showeprint[2][]{arXiv:#2}

\bibitem[Abramson et~al\mbox{.}(2024)]%
        {alphafold3}
\bibfield{author}{\bibinfo{person}{Josh Abramson}, \bibinfo{person}{Jonas
  Adler}, \bibinfo{person}{Jack Dunger}, \bibinfo{person}{Richard Evans},
  \bibinfo{person}{Tim Green}, \bibinfo{person}{Alexander Pritzel},
  {et~al\mbox{.}}} \bibinfo{year}{2024}\natexlab{}.
\newblock \showarticletitle{{Accurate structure prediction of biomolecular
  interactions with AlphaFold 3}}.
\newblock \bibinfo{journal}{\emph{Nature}} \bibinfo{volume}{630},
  \bibinfo{number}{8016} (\bibinfo{year}{2024}), \bibinfo{pages}{493–500}.
\newblock


\bibitem[Aherrahrou et~al\mbox{.}(2024)]%
        {Aherrahrou2024}
\bibfield{author}{\bibinfo{person}{Noura Aherrahrou}, \bibinfo{person}{Hamid
  Tairi}, {and} \bibinfo{person}{Zouhair Aherrahrou}.}
  \bibinfo{year}{2024}\natexlab{}.
\newblock \showarticletitle{{Genomic privacy preservation in genome-wide
  association studies: taxonomy, limitations, challenges, and vision}}.
\newblock \bibinfo{journal}{\emph{Briefings in Bioinformatics}}
  \bibinfo{volume}{25}, \bibinfo{number}{5} (\bibinfo{year}{2024}),
  \bibinfo{pages}{bbae356}.
\newblock


\bibitem[Albanese et~al\mbox{.}(2025)]%
        {woolfson2025computational}
\bibfield{author}{\bibinfo{person}{Katherine~I Albanese},
  \bibinfo{person}{Sophie Barbe}, \bibinfo{person}{Shunsuke Tagami},
  \bibinfo{person}{Derek~N Woolfson}, {and} \bibinfo{person}{Thomas Schiex}.}
  \bibinfo{year}{2025}\natexlab{}.
\newblock \showarticletitle{{Computational protein design}}.
\newblock \bibinfo{journal}{\emph{Nature Reviews Methods Primers}}
  \bibinfo{volume}{5}, \bibinfo{number}{1} (\bibinfo{year}{2025}),
  \bibinfo{pages}{13}.
\newblock


\bibitem[Baker and Church(2024)]%
        {baker2024protein}
\bibfield{author}{\bibinfo{person}{David Baker} {and} \bibinfo{person}{George
  Church}.} \bibinfo{year}{2024}\natexlab{}.
\newblock \showarticletitle{{Protein design meets biosecurity}}.
\newblock \bibinfo{journal}{\emph{Science}} \bibinfo{volume}{383},
  \bibinfo{number}{6681} (\bibinfo{year}{2024}), \bibinfo{pages}{349--349}.
\newblock


\bibitem[Baluja(2017)]%
        {Baluja2017}
\bibfield{author}{\bibinfo{person}{Shumeet Baluja}.}
  \bibinfo{year}{2017}\natexlab{}.
\newblock \showarticletitle{{Hiding Images in Plain Sight: Deep
  Steganography}}. In \bibinfo{booktitle}{\emph{Advances in Neural Information
  Processing Systems}}, Vol.~\bibinfo{volume}{30}.
\newblock


\bibitem[Berman et~al\mbox{.}(2000)]%
        {PDB}
\bibfield{author}{\bibinfo{person}{Helen~M. Berman}, \bibinfo{person}{John
  Westbrook}, \bibinfo{person}{Zukang Feng}, \bibinfo{person}{Gary Gilliland},
  \bibinfo{person}{T.~N. Bhat}, \bibinfo{person}{Helge Weissig},
  {et~al\mbox{.}}} \bibinfo{year}{2000}\natexlab{}.
\newblock \showarticletitle{{The Protein Data Bank}}.
\newblock \bibinfo{journal}{\emph{Nucleic Acids Research}}
  \bibinfo{volume}{28}, \bibinfo{number}{1} (\bibinfo{year}{2000}),
  \bibinfo{pages}{235--242}.
\newblock


\bibitem[Bloomfield et~al\mbox{.}(2024)]%
        {bloomfield2024ai}
\bibfield{author}{\bibinfo{person}{Doni Bloomfield}, \bibinfo{person}{Jaspreet
  Pannu}, \bibinfo{person}{Alex~W. Zhu}, \bibinfo{person}{Madelena~Y. Ng},
  \bibinfo{person}{Ashley Lewis}, \bibinfo{person}{Eran Bendavid},
  {et~al\mbox{.}}} \bibinfo{year}{2024}\natexlab{}.
\newblock \showarticletitle{{AI and biosecurity: The need for governance}}.
\newblock \bibinfo{journal}{\emph{Science}} \bibinfo{volume}{385},
  \bibinfo{number}{6711} (\bibinfo{year}{2024}), \bibinfo{pages}{831--833}.
\newblock


\bibitem[Bonte et~al\mbox{.}(2017)]%
        {bonte2017gwas}
\bibfield{author}{\bibinfo{person}{Charlotte Bonte},
  \bibinfo{person}{Eleftheria Makri}, \bibinfo{person}{Amin Ardeshirdavani},
  \bibinfo{person}{Jaak Simm}, \bibinfo{person}{Yves Moreau}, {and}
  \bibinfo{person}{Frederik Vercauteren}.} \bibinfo{year}{2017}\natexlab{}.
\newblock \bibinfo{title}{{Privacy-Preserving Genome-Wide Association Study is
  Practical.}}
\newblock \bibinfo{numpages}{955}~pages.
\newblock


\bibitem[Chen et~al\mbox{.}(2026a)]%
        {stegavar}
\bibfield{author}{\bibinfo{person}{Lixin Chen}, \bibinfo{person}{Chaomeng
  Chen}, \bibinfo{person}{Jiale Zhou}, \bibinfo{person}{Zhijian Wu}, {and}
  \bibinfo{person}{Xun Lin}.} \bibinfo{year}{2026}\natexlab{a}.
\newblock \showarticletitle{{StegaVAR}: Privacy-Preserving Video Action
  Recognition via Steganographic Domain Analysis}.
\newblock \bibinfo{journal}{\emph{Proceedings of the AAAI Conference on
  Artificial Intelligence}} \bibinfo{volume}{40}, \bibinfo{number}{4}
  (\bibinfo{year}{2026}), \bibinfo{pages}{2930--2938}.
\newblock


\bibitem[Chen et~al\mbox{.}(2026b)]%
        {chen2026ofbd}
\bibfield{author}{\bibinfo{person}{Shenghan Chen}, \bibinfo{person}{Yiming
  Liu}, \bibinfo{person}{Zhipeng Deng}, \bibinfo{person}{Haolin Wang},
  \bibinfo{person}{Jiale Zhou}, \bibinfo{person}{Zhijian Wu},
  \bibinfo{person}{Xiankai Lu}, \bibinfo{person}{Yafei Ou}, {and}
  \bibinfo{person}{Yefeng Zheng}.} \bibinfo{year}{2026}\natexlab{b}.
\newblock \showarticletitle{OFBD: Object-Focused Background Debiasing for
  Long-Tailed Learning}.
\newblock \bibinfo{journal}{\emph{arXiv preprint arXiv:2609.37331}}
  (\bibinfo{year}{2026}).
\newblock


\bibitem[Chen et~al\mbox{.}(2026c)]%
        {Chen_2026_CVPR}
\bibfield{author}{\bibinfo{person}{Shenghan Chen}, \bibinfo{person}{Yiming
  Liu}, \bibinfo{person}{Yanzhen Wang}, \bibinfo{person}{Yujia Wang}, {and}
  \bibinfo{person}{Xiankai Lu}.} \bibinfo{year}{2026}\natexlab{c}.
\newblock \showarticletitle{Reframing Long-Tailed Learning via Loss Landscape
  Geometry}. In \bibinfo{booktitle}{\emph{Proceedings of the IEEE/CVF
  Conference on Computer Vision and Pattern Recognition (CVPR)}}.
  \bibinfo{pages}{22227--22237}.
\newblock


\bibitem[Chen et~al\mbox{.}(2025)]%
        {chen2025watermark}
\bibfield{author}{\bibinfo{person}{Yanshuo Chen}, \bibinfo{person}{Zhengmian
  Hu}, \bibinfo{person}{Yihan Wu}, \bibinfo{person}{Ruibo Chen},
  \bibinfo{person}{Yongrui Jin}, \bibinfo{person}{Marcus Zhan},
  \bibinfo{person}{Chengjin Xie}, \bibinfo{person}{Wei Chen}, {and}
  \bibinfo{person}{Heng Huang}.} \bibinfo{year}{2025}\natexlab{}.
\newblock \showarticletitle{{Enhancing privacy in biosecurity with watermarked
  protein design}}.
\newblock \bibinfo{journal}{\emph{Bioinformatics}} \bibinfo{volume}{41},
  \bibinfo{number}{7} (\bibinfo{year}{2025}), \bibinfo{pages}{btaf141}.
\newblock


\bibitem[Dauparas et~al\mbox{.}(2022)]%
        {ProteinMPNN2022}
\bibfield{author}{\bibinfo{person}{J. Dauparas}, \bibinfo{person}{I.
  Anishchenko}, \bibinfo{person}{N. Bennett}, \bibinfo{person}{H. Bai},
  \bibinfo{person}{R.~J. Ragotte}, \bibinfo{person}{L.~F. Milles},
  {et~al\mbox{.}}} \bibinfo{year}{2022}\natexlab{}.
\newblock \showarticletitle{{Robust deep learning–based protein sequence
  design using ProteinMPNN}}.
\newblock \bibinfo{journal}{\emph{Science}} \bibinfo{volume}{378},
  \bibinfo{number}{6615} (\bibinfo{year}{2022}), \bibinfo{pages}{49--56}.
\newblock


\bibitem[Fan et~al\mbox{.}(2023)]%
        {fan2023cdconv}
\bibfield{author}{\bibinfo{person}{Hehe Fan}, \bibinfo{person}{Zhangyang Wang},
  \bibinfo{person}{Yi Yang}, {and} \bibinfo{person}{Mohan Kankanhalli}.}
  \bibinfo{year}{2023}\natexlab{}.
\newblock \showarticletitle{{Continuous-Discrete Convolution for
  Geometry-Sequence Modeling in Proteins}}. In \bibinfo{booktitle}{\emph{The
  Eleventh International Conference on Learning Representations}}.
\newblock


\bibitem[Guo et~al\mbox{.}(2026)]%
        {Guo2026splats}
\bibfield{author}{\bibinfo{person}{Yijia Guo}, \bibinfo{person}{Wenkai Huang},
  \bibinfo{person}{Yang Li}, \bibinfo{person}{Gaolei Li}, \bibinfo{person}{Hang
  Zhang}, \bibinfo{person}{Liwen Hu}, \bibinfo{person}{Jianhua Li},
  \bibinfo{person}{Tiejun Huang}, {and} \bibinfo{person}{Lei Ma}.}
  \bibinfo{year}{2026}\natexlab{}.
\newblock \showarticletitle{{Splats in Splats: Robust and Effective 3D
  Steganography Towards Gaussian Splatting}}.
\newblock \bibinfo{journal}{\emph{Proceedings of the AAAI Conference on
  Artificial Intelligence}} \bibinfo{volume}{40}, \bibinfo{number}{6}
  (\bibinfo{year}{2026}), \bibinfo{pages}{4485–4493}.
\newblock


\bibitem[Hanser(2023)]%
        {Hanser2023}
\bibfield{author}{\bibinfo{person}{Thierry Hanser}.}
  \bibinfo{year}{2023}\natexlab{}.
\newblock \showarticletitle{{Federated learning for molecular discovery}}.
\newblock \bibinfo{journal}{\emph{Current Opinion in Structural Biology}}
  \bibinfo{volume}{79} (\bibinfo{year}{2023}), \bibinfo{pages}{102545}.
\newblock


\bibitem[Hanser et~al\mbox{.}(2025)]%
        {Hanser2025}
\bibfield{author}{\bibinfo{person}{Thierry Hanser}, \bibinfo{person}{Ernst
  Ahlberg}, \bibinfo{person}{Alexander Amberg}, \bibinfo{person}{Lennart~T.
  Anger}, \bibinfo{person}{Chris Barber}, \bibinfo{person}{Richard~J. Brennan},
  {et~al\mbox{.}}} \bibinfo{year}{2025}\natexlab{}.
\newblock \showarticletitle{{Data-driven federated learning in drug discovery
  with knowledge distillation}}.
\newblock \bibinfo{journal}{\emph{Nature Machine Intelligence}}
  \bibinfo{volume}{7}, \bibinfo{number}{3} (\bibinfo{year}{2025}),
  \bibinfo{pages}{423–436}.
\newblock


\bibitem[Hu et~al\mbox{.}(2025)]%
        {molmark}
\bibfield{author}{\bibinfo{person}{Runwen Hu}, \bibinfo{person}{Peilin Chen},
  \bibinfo{person}{Keyan Ding}, {and} \bibinfo{person}{Shiqi Wang}.}
  \bibinfo{year}{2025}\natexlab{}.
\newblock \bibinfo{title}{{MolMark: Safeguarding Molecular Structures through
  Learnable Atom-Level Watermarking}}.
\newblock
\shownote{arXiv:2508.17702}.
\newblock
\showeprint[arxiv]{2508.17702}


\bibitem[Ingraham et~al\mbox{.}(2023)]%
        {Chroma2023}
\bibfield{author}{\bibinfo{person}{John~B. Ingraham}, \bibinfo{person}{Max
  Baranov}, \bibinfo{person}{Zak Costello}, \bibinfo{person}{Karl~W. Barber},
  \bibinfo{person}{Wujie Wang}, \bibinfo{person}{Ahmed Ismail},
  {et~al\mbox{.}}} \bibinfo{year}{2023}\natexlab{}.
\newblock \showarticletitle{{Illuminating protein space with a programmable
  generative model}}.
\newblock \bibinfo{journal}{\emph{Nature}} \bibinfo{volume}{623},
  \bibinfo{number}{7989} (\bibinfo{year}{2023}), \bibinfo{pages}{1070–1078}.
\newblock


\bibitem[Jing et~al\mbox{.}(2021b)]%
        {jing2021learning}
\bibfield{author}{\bibinfo{person}{Bowen Jing}, \bibinfo{person}{Stephan
  Eismann}, \bibinfo{person}{Patricia Suriana}, \bibinfo{person}{Raphael
  John~Lamarre Townshend}, {and} \bibinfo{person}{Ron Dror}.}
  \bibinfo{year}{2021}\natexlab{b}.
\newblock \showarticletitle{{Learning from Protein Structure with Geometric
  Vector Perceptrons}}. In \bibinfo{booktitle}{\emph{International Conference
  on Learning Representations}}.
\newblock


\bibitem[Jing et~al\mbox{.}(2021a)]%
        {Jing2021HiNet}
\bibfield{author}{\bibinfo{person}{Junpeng Jing}, \bibinfo{person}{Xin Deng},
  \bibinfo{person}{Mai Xu}, \bibinfo{person}{Jianyi Wang}, {and}
  \bibinfo{person}{Zhenyu Guan}.} \bibinfo{year}{2021}\natexlab{a}.
\newblock \showarticletitle{{HiNet: Deep Image Hiding by Invertible Network}}.
  In \bibinfo{booktitle}{\emph{Proceedings of the IEEE/CVF International
  Conference on Computer Vision}}. \bibinfo{pages}{4733--4742}.
\newblock


\bibitem[Jumper et~al\mbox{.}(2021)]%
        {alphafold2}
\bibfield{author}{\bibinfo{person}{John Jumper}, \bibinfo{person}{Richard
  Evans}, \bibinfo{person}{Alexander Pritzel}, \bibinfo{person}{Tim Green},
  \bibinfo{person}{Michael Figurnov}, \bibinfo{person}{Olaf Ronneberger},
  {et~al\mbox{.}}} \bibinfo{year}{2021}\natexlab{}.
\newblock \showarticletitle{{Highly accurate protein structure prediction with
  AlphaFold}}.
\newblock \bibinfo{journal}{\emph{Nature}} \bibinfo{volume}{596},
  \bibinfo{number}{7873} (\bibinfo{year}{2021}), \bibinfo{pages}{583–589}.
\newblock


\bibitem[Kaissis et~al\mbox{.}(2021)]%
        {kaissis2021primia}
\bibfield{author}{\bibinfo{person}{Georgios Kaissis},
  \bibinfo{person}{Alexander Ziller}, \bibinfo{person}{Jonathan
  Passerat-Palmbach}, \bibinfo{person}{Théo Ryffel}, \bibinfo{person}{Dmitrii
  Usynin}, \bibinfo{person}{Andrew Trask}, {et~al\mbox{.}}}
  \bibinfo{year}{2021}\natexlab{}.
\newblock \showarticletitle{{End-to-end privacy preserving deep learning on
  multi-institutional medical imaging}}.
\newblock \bibinfo{journal}{\emph{Nature Machine Intelligence}}
  \bibinfo{volume}{3}, \bibinfo{number}{6} (\bibinfo{year}{2021}),
  \bibinfo{pages}{473–484}.
\newblock


\bibitem[Koh et~al\mbox{.}(2025)]%
        {Koh2025}
\bibfield{author}{\bibinfo{person}{Huan~Yee Koh}, \bibinfo{person}{Yizhen
  Zheng}, \bibinfo{person}{Madeleine Yang}, \bibinfo{person}{Rohit Arora},
  \bibinfo{person}{Geoffrey~I. Webb}, \bibinfo{person}{Shirui Pan},
  {et~al\mbox{.}}} \bibinfo{year}{2025}\natexlab{}.
\newblock \showarticletitle{{AI-driven protein design}}.
\newblock \bibinfo{journal}{\emph{Nature Reviews Bioengineering}}
  \bibinfo{volume}{3}, \bibinfo{number}{12} (\bibinfo{year}{2025}),
  \bibinfo{pages}{1034--1056}.
\newblock


\bibitem[Kryshtafovych et~al\mbox{.}(2021)]%
        {casp14}
\bibfield{author}{\bibinfo{person}{Andriy Kryshtafovych},
  \bibinfo{person}{Torsten Schwede}, \bibinfo{person}{Maya Topf},
  \bibinfo{person}{Krzysztof Fidelis}, {and} \bibinfo{person}{John Moult}.}
  \bibinfo{year}{2021}\natexlab{}.
\newblock \showarticletitle{{Critical assessment of methods of protein
  structure prediction (CASP)—Round XIV}}.
\newblock \bibinfo{journal}{\emph{Proteins: Structure, Function, and
  Bioinformatics}} \bibinfo{volume}{89}, \bibinfo{number}{12}
  (\bibinfo{year}{2021}), \bibinfo{pages}{1607--1617}.
\newblock


\bibitem[Kryshtafovych et~al\mbox{.}(2023)]%
        {casp15}
\bibfield{author}{\bibinfo{person}{Andriy Kryshtafovych},
  \bibinfo{person}{Torsten Schwede}, \bibinfo{person}{Maya Topf},
  \bibinfo{person}{Krzysztof Fidelis}, {and} \bibinfo{person}{John Moult}.}
  \bibinfo{year}{2023}\natexlab{}.
\newblock \showarticletitle{{Critical assessment of methods of protein
  structure prediction (CASP)—Round XV}}.
\newblock \bibinfo{journal}{\emph{Proteins: Structure, Function, and
  Bioinformatics}} \bibinfo{volume}{91}, \bibinfo{number}{12}
  (\bibinfo{year}{2023}), \bibinfo{pages}{1539--1549}.
\newblock


\bibitem[Li et~al\mbox{.}(2023)]%
        {li2022steganerf}
\bibfield{author}{\bibinfo{person}{Chenxin Li}, \bibinfo{person}{Brandon~Y.
  Feng}, \bibinfo{person}{Zhiwen Fan}, \bibinfo{person}{Panwang Pan}, {and}
  \bibinfo{person}{Zhangyang Wang}.} \bibinfo{year}{2023}\natexlab{}.
\newblock \bibinfo{title}{{StegaNeRF: Embedding Invisible Information within
  Neural Radiance Fields}}.
\newblock \bibinfo{numpages}{441-453}~pages.
\newblock


\bibitem[Li et~al\mbox{.}(2025)]%
        {Li2025CoAS}
\bibfield{author}{\bibinfo{person}{Yiming Li}, \bibinfo{person}{Kejiang Chen},
  \bibinfo{person}{Yaofei Wang}, \bibinfo{person}{Xin Zhang},
  \bibinfo{person}{Guanjie Wang}, \bibinfo{person}{Weiming Zhang}, {and}
  \bibinfo{person}{Nenghai Yu}.} \bibinfo{year}{2025}\natexlab{}.
\newblock \showarticletitle{{CoAS: Composite Audio Steganography Based on Text
  and Speech Synthesis}}.
\newblock \bibinfo{journal}{\emph{IEEE Transactions on Information Forensics
  and Security}}  \bibinfo{volume}{20} (\bibinfo{year}{2025}),
  \bibinfo{pages}{5978--5991}.
\newblock


\bibitem[Lin et~al\mbox{.}(2024)]%
        {hidemia}
\bibfield{author}{\bibinfo{person}{Xun Lin}, \bibinfo{person}{Yi Yu},
  \bibinfo{person}{Zitong Yu}, \bibinfo{person}{Ruohan Meng},
  \bibinfo{person}{Jiale Zhou}, \bibinfo{person}{Ajian Liu},
  \bibinfo{person}{Yizhong Liu}, \bibinfo{person}{Shuai Wang},
  \bibinfo{person}{Wenzhong Tang}, \bibinfo{person}{Zhen Lei}, {and}
  \bibinfo{person}{Alex Kot}.} \bibinfo{year}{2024}\natexlab{}.
\newblock \showarticletitle{{HideMIA}: Hidden Wavelet Mining for
  Privacy-Enhancing Medical Image Analysis}. In
  \bibinfo{booktitle}{\emph{Proceedings of the 32nd ACM International
  Conference on Multimedia}}. \bibinfo{pages}{8110--8119}.
\newblock


\bibitem[Listgarten and Jiang(2026)]%
        {Listgarten2026}
\bibfield{author}{\bibinfo{person}{Jennifer Listgarten} {and}
  \bibinfo{person}{Hanlun Jiang}.} \bibinfo{year}{2026}\natexlab{}.
\newblock \showarticletitle{{How artificial intelligence is reengineering
  protein engineering}}.
\newblock \bibinfo{journal}{\emph{Science}} \bibinfo{volume}{392},
  \bibinfo{number}{6794} (\bibinfo{year}{2026}), \bibinfo{pages}{159--166}.
\newblock


\bibitem[Lu et~al\mbox{.}(2021)]%
        {Lu2021ISN}
\bibfield{author}{\bibinfo{person}{Shao-Ping Lu}, \bibinfo{person}{Rong Wang},
  \bibinfo{person}{Tao Zhong}, {and} \bibinfo{person}{Paul~L. Rosin}.}
  \bibinfo{year}{2021}\natexlab{}.
\newblock \showarticletitle{{Large-Capacity Image Steganography Based on
  Invertible Neural Networks}}. In \bibinfo{booktitle}{\emph{Proceedings of the
  IEEE/CVF Conference on Computer Vision and Pattern Recognition}}.
  \bibinfo{pages}{10816--10825}.
\newblock


\bibitem[Ma et~al\mbox{.}(2026)]%
        {ma2026stegaffd}
\bibfield{author}{\bibinfo{person}{Guoqing Ma}, \bibinfo{person}{Xun Lin},
  \bibinfo{person}{Hui Ma}, \bibinfo{person}{Ajian Liu},
  \bibinfo{person}{Yizhong Liu}, \bibinfo{person}{Wenzhong Tang},
  \bibinfo{person}{Shan Yu}, \bibinfo{person}{Chenqi Kong}, {and}
  \bibinfo{person}{Yi Yu}.} \bibinfo{year}{2026}\natexlab{}.
\newblock \showarticletitle{{StegaFFD}: privacy-preserving face forgery
  detection via fine-grained Steganographic domain lifting}.
\newblock \bibinfo{journal}{\emph{Machine Intelligence Research}}
  \bibinfo{volume}{23}, \bibinfo{number}{2} (\bibinfo{year}{2026}),
  \bibinfo{pages}{409--428}.
\newblock


\bibitem[Mou et~al\mbox{.}(2023)]%
        {Mou2023LFVSN}
\bibfield{author}{\bibinfo{person}{Chong Mou}, \bibinfo{person}{Youmin Xu},
  \bibinfo{person}{Jiechong Song}, \bibinfo{person}{Chen Zhao},
  \bibinfo{person}{Bernard Ghanem}, {and} \bibinfo{person}{Jian Zhang}.}
  \bibinfo{year}{2023}\natexlab{}.
\newblock \showarticletitle{{Large-Capacity and Flexible Video Steganography
  via Invertible Neural Network}}. In \bibinfo{booktitle}{\emph{Proceedings of
  the IEEE/CVF Conference on Computer Vision and Pattern Recognition}}.
  \bibinfo{pages}{22606--22615}.
\newblock


\bibitem[Namazi et~al\mbox{.}(2025)]%
        {namazi2025framework}
\bibfield{author}{\bibinfo{person}{Mina Namazi}, \bibinfo{person}{Mohammadali
  Farahpoor}, \bibinfo{person}{Erman Ayday}, {and} \bibinfo{person}{Fernando
  Pérez-González}.} \bibinfo{year}{2025}\natexlab{}.
\newblock \showarticletitle{{Privacy-preserving framework for genomic
  computations via multi-key homomorphic encryption}}.
\newblock \bibinfo{journal}{\emph{Bioinformatics}} \bibinfo{volume}{41},
  \bibinfo{number}{3} (\bibinfo{year}{2025}), \bibinfo{pages}{btae754}.
\newblock


\bibitem[Prihoda et~al\mbox{.}(2026)]%
        {Prihoda2026Ovo}
\bibfield{author}{\bibinfo{person}{David Prihoda}, \bibinfo{person}{Marco
  Ancona}, \bibinfo{person}{Tereza Calounova}, \bibinfo{person}{Adam Kral},
  \bibinfo{person}{Lukas Polak}, \bibinfo{person}{Hugo Hrban},
  \bibinfo{person}{Nicholas~J. Dickens}, {and} \bibinfo{person}{Danny~A.
  Bitton}.} \bibinfo{year}{2026}\natexlab{}.
\newblock \showarticletitle{{Ovo, an Open-Source Ecosystem for De Novo Protein
  Design}}.
\newblock \bibinfo{journal}{\emph{Communications Biology}}
  (\bibinfo{year}{2026}).
\newblock


\bibitem[Ren et~al\mbox{.}(2025)]%
        {ren2025glitters}
\bibfield{author}{\bibinfo{person}{Yan Ren}, \bibinfo{person}{Shilin Lu}, {and}
  \bibinfo{person}{Adams Wai-Kin Kong}.} \bibinfo{year}{2025}\natexlab{}.
\newblock \bibinfo{title}{{All That Glitters Is Not Gold: Key-Secured 3D
  Secrets within 3D Gaussian Splatting}}.
\newblock
\shownote{arXiv:2503.07191}.
\newblock
\showeprint[arxiv]{2503.07191}


\bibitem[Rieke et~al\mbox{.}(2020)]%
        {rieke2020future}
\bibfield{author}{\bibinfo{person}{Nicola Rieke}, \bibinfo{person}{Jonny
  Hancox}, \bibinfo{person}{Wenqi Li}, \bibinfo{person}{Fausto Milletarì},
  \bibinfo{person}{Holger~R. Roth}, \bibinfo{person}{Shadi Albarqouni},
  {et~al\mbox{.}}} \bibinfo{year}{2020}\natexlab{}.
\newblock \showarticletitle{{The future of digital health with federated
  learning}}.
\newblock \bibinfo{journal}{\emph{npj Digital Medicine}} \bibinfo{volume}{3},
  \bibinfo{number}{1} (\bibinfo{year}{2020}), \bibinfo{pages}{119}.
\newblock


\bibitem[Robin et~al\mbox{.}(2021)]%
        {cameo}
\bibfield{author}{\bibinfo{person}{Xavier Robin}, \bibinfo{person}{Juergen
  Haas}, \bibinfo{person}{Rafal Gumienny}, \bibinfo{person}{Anna Smolinski},
  \bibinfo{person}{Gerardo Tauriello}, {and} \bibinfo{person}{Torsten
  Schwede}.} \bibinfo{year}{2021}\natexlab{}.
\newblock \showarticletitle{{Continuous Automated Model EvaluatiOn
  (CAMEO)—Perspectives on the future of fully automated evaluation of
  structure prediction methods}}.
\newblock \bibinfo{journal}{\emph{Proteins: Structure, Function, and
  Bioinformatics}} \bibinfo{volume}{89}, \bibinfo{number}{12}
  (\bibinfo{year}{2021}), \bibinfo{pages}{1977--1986}.
\newblock


\bibitem[Senf et~al\mbox{.}(2021)]%
        {Senf2021}
\bibfield{author}{\bibinfo{person}{Alexander Senf}, \bibinfo{person}{Robert
  Davies}, \bibinfo{person}{Frédéric Haziza}, \bibinfo{person}{John
  Marshall}, \bibinfo{person}{Juan Troncoso-Pastoriza}, \bibinfo{person}{Oliver
  Hofmann}, {and} \bibinfo{person}{Thomas~M. Keane}.}
  \bibinfo{year}{2021}\natexlab{}.
\newblock \showarticletitle{{Crypt4GH: a file format standard enabling native
  access to encrypted data}}.
\newblock \bibinfo{journal}{\emph{Bioinformatics}} \bibinfo{volume}{37},
  \bibinfo{number}{17} (\bibinfo{year}{2021}), \bibinfo{pages}{2753--2754}.
\newblock


\bibitem[Sheller et~al\mbox{.}(2020)]%
        {sheller2020federated}
\bibfield{author}{\bibinfo{person}{Micah~J. Sheller}, \bibinfo{person}{Brandon
  Edwards}, \bibinfo{person}{G.~Anthony Reina}, \bibinfo{person}{Jason Martin},
  \bibinfo{person}{Sarthak Pati}, \bibinfo{person}{Aikaterini Kotrotsou},
  {et~al\mbox{.}}} \bibinfo{year}{2020}\natexlab{}.
\newblock \showarticletitle{{Federated learning in medicine: facilitating
  multi-institutional collaborations without sharing patient data}}.
\newblock \bibinfo{journal}{\emph{Scientific Reports}} \bibinfo{volume}{10},
  \bibinfo{number}{1} (\bibinfo{year}{2020}), \bibinfo{pages}{12598}.
\newblock


\bibitem[Swaminathan et~al\mbox{.}(2025)]%
        {Swaminathan2025}
\bibfield{author}{\bibinfo{person}{Arjhun Swaminathan}, \bibinfo{person}{Anika
  Hannemann}, \bibinfo{person}{Ali~Burak Ünal}, \bibinfo{person}{Nico
  Pfeifer}, {and} \bibinfo{person}{Mete Akgün}.}
  \bibinfo{year}{2025}\natexlab{}.
\newblock \showarticletitle{{PP-GWAS: Privacy Preserving Multi-Site Genome-wide
  Association Studies}}.
\newblock \bibinfo{journal}{\emph{Nature Communications}} \bibinfo{volume}{16},
  \bibinfo{number}{1} (\bibinfo{year}{2025}), \bibinfo{pages}{11030}.
\newblock


\bibitem[Tancik et~al\mbox{.}(2020)]%
        {Tancik2020}
\bibfield{author}{\bibinfo{person}{Matthew Tancik}, \bibinfo{person}{Ben
  Mildenhall}, {and} \bibinfo{person}{Ren Ng}.}
  \bibinfo{year}{2020}\natexlab{}.
\newblock \showarticletitle{{StegaStamp: Invisible Hyperlinks in Physical
  Photographs}}. In \bibinfo{booktitle}{\emph{Proceedings of the IEEE/CVF
  Conference on Computer Vision and Pattern Recognition}}.
\newblock


\bibitem[Voisin et~al\mbox{.}(2021)]%
        {Voisin2021}
\bibfield{author}{\bibinfo{person}{Craig Voisin}, \bibinfo{person}{Mikael
  Linden}, \bibinfo{person}{Stephanie~O.M. Dyke}, \bibinfo{person}{Sarion~R.
  Bowers}, \bibinfo{person}{Pinar Alper}, \bibinfo{person}{Maxmillian~P.
  Barkley}, {et~al\mbox{.}}} \bibinfo{year}{2021}\natexlab{}.
\newblock \showarticletitle{{GA4GH Passport standard for digital identity and
  access permissions}}.
\newblock \bibinfo{journal}{\emph{Cell Genomics}} \bibinfo{volume}{1},
  \bibinfo{number}{2} (\bibinfo{year}{2021}), \bibinfo{pages}{100030}.
\newblock


\bibitem[Wang et~al\mbox{.}(2025)]%
        {wang2025safeguards}
\bibfield{author}{\bibinfo{person}{Mengdi Wang}, \bibinfo{person}{Zaixi Zhang},
  \bibinfo{person}{Amrit~Singh Bedi}, \bibinfo{person}{Alvaro Velasquez},
  \bibinfo{person}{Stephanie Guerra}, \bibinfo{person}{Sheng Lin-Gibson},
  {et~al\mbox{.}}} \bibinfo{year}{2025}\natexlab{}.
\newblock \showarticletitle{{A call for built-in biosecurity safeguards for
  generative AI tools}}.
\newblock \bibinfo{journal}{\emph{Nature Biotechnology}} \bibinfo{volume}{43},
  \bibinfo{number}{6} (\bibinfo{year}{2025}), \bibinfo{pages}{845--847}.
\newblock


\bibitem[Watson et~al\mbox{.}(2023)]%
        {RFdiffusion2023}
\bibfield{author}{\bibinfo{person}{Joseph~L. Watson}, \bibinfo{person}{David
  Juergens}, \bibinfo{person}{Nathaniel~R. Bennett}, \bibinfo{person}{Brian~L.
  Trippe}, \bibinfo{person}{Jason Yim}, \bibinfo{person}{Helen~E. Eisenach},
  {et~al\mbox{.}}} \bibinfo{year}{2023}\natexlab{}.
\newblock \showarticletitle{{De novo design of protein structure and function
  with RFdiffusion}}.
\newblock \bibinfo{journal}{\emph{Nature}} \bibinfo{volume}{620},
  \bibinfo{number}{7976} (\bibinfo{year}{2023}), \bibinfo{pages}{1089–1100}.
\newblock


\bibitem[Weng et~al\mbox{.}(2019)]%
        {weng}
\bibfield{author}{\bibinfo{person}{Xinyu Weng}, \bibinfo{person}{Yongzhi Li},
  \bibinfo{person}{Lu Chi}, {and} \bibinfo{person}{Yadong Mu}.}
  \bibinfo{year}{2019}\natexlab{}.
\newblock \showarticletitle{{High-Capacity Convolutional Video Steganography
  with Temporal Residual Modeling}}. In \bibinfo{booktitle}{\emph{Proceedings
  of the 2019 on International Conference on Multimedia Retrieval}}.
  \bibinfo{pages}{87–95}.
\newblock


\bibitem[Yang et~al\mbox{.}(2025)]%
        {yang2025concealgs}
\bibfield{author}{\bibinfo{person}{Yifeng Yang}, \bibinfo{person}{Hengyu Liu},
  \bibinfo{person}{Chenxin Li}, \bibinfo{person}{Yining Sun},
  \bibinfo{person}{Wuyang Li}, \bibinfo{person}{Yifan Liu},
  \bibinfo{person}{Yiyang Lin}, \bibinfo{person}{Yixuan Yuan}, {and}
  \bibinfo{person}{Nanyang Ye}.} \bibinfo{year}{2025}\natexlab{}.
\newblock \showarticletitle{{ConcealGS: Concealing Invisible Copyright
  Information in 3D Gaussian Splatting}}. In \bibinfo{booktitle}{\emph{2025
  IEEE International Conference on Acoustics, Speech and Signal Processing}}.
  \bibinfo{pages}{1--5}.
\newblock


\bibitem[Yim et~al\mbox{.}(2023)]%
        {frameflow}
\bibfield{author}{\bibinfo{person}{Jason Yim}, \bibinfo{person}{Andrew
  Campbell}, \bibinfo{person}{Andrew Y.~K. Foong}, \bibinfo{person}{Michael
  Gastegger}, \bibinfo{person}{José Jiménez-Luna}, \bibinfo{person}{Sarah
  Lewis}, {et~al\mbox{.}}} \bibinfo{year}{2023}\natexlab{}.
\newblock \bibinfo{title}{{Fast protein backbone generation with SE(3) flow
  matching}}.
\newblock
\shownote{arXiv:2310.05297}.
\newblock
\showeprint[arxiv]{2310.05297}


\bibitem[Yuan et~al\mbox{.}(2026)]%
        {casp16}
\bibfield{author}{\bibinfo{person}{Rongqing Yuan}, \bibinfo{person}{Jing
  Zhang}, \bibinfo{person}{Andriy Kryshtafovych}, \bibinfo{person}{R.~Dustin
  Schaeffer}, \bibinfo{person}{Jian Zhou}, \bibinfo{person}{Qian Cong}, {and}
  \bibinfo{person}{Nick~V. Grishin}.} \bibinfo{year}{2026}\natexlab{}.
\newblock \showarticletitle{{CASP16 Protein Monomer Structure Prediction
  Assessment}}.
\newblock \bibinfo{journal}{\emph{Proteins: Structure, Function, and
  Bioinformatics}} \bibinfo{volume}{94}, \bibinfo{number}{1}
  (\bibinfo{year}{2026}), \bibinfo{pages}{86--105}.
\newblock


\bibitem[Zhang et~al\mbox{.}(2019)]%
        {Zhang2019SteganoGAN}
\bibfield{author}{\bibinfo{person}{Kevin~Alex Zhang}, \bibinfo{person}{Alfredo
  Cuesta-Infante}, \bibinfo{person}{Lei Xu}, {and} \bibinfo{person}{Kalyan
  Veeramachaneni}.} \bibinfo{year}{2019}\natexlab{}.
\newblock \bibinfo{title}{{SteganoGAN: High Capacity Image Steganography with
  GANs}}.
\newblock
\shownote{arXiv:1901.03892}.
\newblock
\showeprint[arxiv]{1901.03892}


\bibitem[Zhang et~al\mbox{.}(2026)]%
        {FedLG2026}
\bibfield{author}{\bibinfo{person}{Liang Zhang}, \bibinfo{person}{Juan Zhang},
  \bibinfo{person}{Rui Huang}, \bibinfo{person}{Yiwen Wang},
  \bibinfo{person}{Linjing Liu}, \bibinfo{person}{Yanyong Zhang},
  {et~al\mbox{.}}} \bibinfo{year}{2026}\natexlab{}.
\newblock \showarticletitle{{A federated graph learning method to realize
  multi-party collaboration for molecular discovery}}.
\newblock \bibinfo{journal}{\emph{Nature Machine Intelligence}}
  \bibinfo{volume}{8}, \bibinfo{number}{2} (\bibinfo{year}{2026}),
  \bibinfo{pages}{246–256}.
\newblock


\bibitem[Zhang et~al\mbox{.}(2024b)]%
        {gshider}
\bibfield{author}{\bibinfo{person}{Xuanyu Zhang}, \bibinfo{person}{Jiarui
  Meng}, \bibinfo{person}{Runyi Li}, \bibinfo{person}{Zhipei Xu},
  \bibinfo{person}{Yongbing Zhang}, {and} \bibinfo{person}{Jian Zhang}.}
  \bibinfo{year}{2024}\natexlab{b}.
\newblock \showarticletitle{{GS-Hider: Hiding Messages into 3D Gaussian
  Splatting}}. In \bibinfo{booktitle}{\emph{Advances in Neural Information
  Processing Systems}}, Vol.~\bibinfo{volume}{37}.
  \bibinfo{pages}{49780--49805}.
\newblock


\bibitem[Zhang et~al\mbox{.}(2024a)]%
        {foldmark}
\bibfield{author}{\bibinfo{person}{Zaixi Zhang}, \bibinfo{person}{Ruofan Jin},
  \bibinfo{person}{Kaidi Fu}, \bibinfo{person}{Le Cong},
  \bibinfo{person}{Marinka Zitnik}, {and} \bibinfo{person}{Mengdi Wang}.}
  \bibinfo{year}{2024}\natexlab{a}.
\newblock \showarticletitle{{FoldMark: Protecting Protein Generative Models
  with Watermarking}}.
\newblock \bibinfo{journal}{\emph{bioRxiv}} (\bibinfo{year}{2024}),
  \bibinfo{pages}{2024--10}.
\newblock


\bibitem[Zhu et~al\mbox{.}(2018)]%
        {Zhu2018HiDDeN}
\bibfield{author}{\bibinfo{person}{Jiren Zhu}, \bibinfo{person}{Russell
  Kaplan}, \bibinfo{person}{Justin Johnson}, {and} \bibinfo{person}{Li
  Fei-Fei}.} \bibinfo{year}{2018}\natexlab{}.
\newblock \showarticletitle{{HiDDeN: Hiding Data with Deep Networks}}. In
  \bibinfo{booktitle}{\emph{Proceedings of the European Conference on Computer
  Vision}}.
\newblock


\bibitem[Zhuo et~al\mbox{.}(2023)]%
        {Zhuo2024Audio}
\bibfield{author}{\bibinfo{person}{Peiwen Zhuo}, \bibinfo{person}{Diqun Yan},
  \bibinfo{person}{Kaiyu Ying}, \bibinfo{person}{Rangding Wang}, {and}
  \bibinfo{person}{Li Dong}.} \bibinfo{year}{2023}\natexlab{}.
\newblock \showarticletitle{{Audio steganography cover enhancement via
  reinforcement learning}}.
\newblock \bibinfo{journal}{\emph{Signal, Image and Video Processing}}
  \bibinfo{volume}{18}, \bibinfo{number}{2} (\bibinfo{year}{2023}),
  \bibinfo{pages}{1007–1013}.
\newblock


\end{thebibliography}
\endgroup

%%%%%%%%%%%%%%%%%%%%%%%%%%%%%%%%%%%%%%%%%%%%%%%%%%%%%%%%%%%%

\appendix

\section{Technical Appendices and Supplementary Material}
\label{app:outline}

\subsection{Protein Steganography Compared with Conventional Modalities}
\label{app:modality-comparison}

Protein steganography combines a molecular carrier with a full biomolecular payload. Table~\ref{tab:modality_comparison} summarizes the resulting differences from conventional modalities. Images, audio, and video organize information on regular spatial or temporal neighborhoods and primarily measure carrier quality through perception. A protein backbone couples sequence-local bonds, nonlocal residue contacts, typed atoms, and global fold geometry. Its payload may also be an entire backbone or amino-acid sequence with downstream design utility. Effective hiding must therefore coordinate carrier fidelity, molecular regularity, relational payload recovery, and biological semantics across multiple representation scales.

\begin{table*}[t]
\centering
\footnotesize
\setlength{\tabcolsep}{5pt}
\renewcommand{\arraystretch}{1.08}
\caption{Comparison between protein steganography and conventional information-hiding modalities.}
\label{tab:modality_comparison}
\resizebox{\textwidth}{!}{
\begin{tabular}{lccccc}
\toprule
 & \textbf{Images} & \textbf{Audio} & \textbf{Video} & \textbf{3D Media} & \textbf{Proteins} \\
\midrule
\textbf{Carrier} 
& Pixels 
& Waveform 
& Frames 
& Points / Mesh 
& Backbone \\

\textbf{Dimension} 
& 2D / 3D 
& 1D / 2D 
& 2D + Time 
& 3D 
& 3D \\

\textbf{Secret} 
& Bits / Image 
& Bits / Speech 
& Bits / Video 
& Bits / Code 
& Backbone / Sequence \\

\textbf{Structure} 
& Grid 
& Temporal 
& Spatio-temporal 
& Geometric 
& Molecular \\

\textbf{Constraint} 
& Visual quality 
& Auditory quality 
& Motion consistency 
& Shape fidelity 
& Backbone geometry \\

\textbf{Sensitivity} 
& Low 
& Moderate 
& Moderate 
& Moderate 
& High \\

\textbf{Semantics} 
& Perceptual 
& Perceptual 
& Perceptual 
& Geometric 
& Biological \\

\textbf{Payload Utility} 
& Visual recovery 
& Signal recovery 
& Video recovery 
& Scene recovery 
& Design recovery \\

\textbf{Main Challenge} 
& Imperceptibility 
& Psychoacoustics 
& Temporal coherence 
& View consistency 
& Geometry + Function \\

\bottomrule
\end{tabular}
}
\vspace{-1.0em}
\end{table*}

\subsection{Practical Use Cases of Protein Steganography}
\label{app:use_cases}

Protein steganography supports the growing movement of intermediate design assets across AI-driven protein workflows. Candidate backbones and sequences routinely pass between generative models, inverse-folding tools, structure predictors, shared storage, and scientific collaborators. ProHider converts an explicit structural or sequence asset into a globally cover-like backbone representation for these transfers, allowing the intended receiver to reconstruct the payload at the next authorized stage.

\begin{figure}[t]
    \centering
    \includegraphics[width=\linewidth]{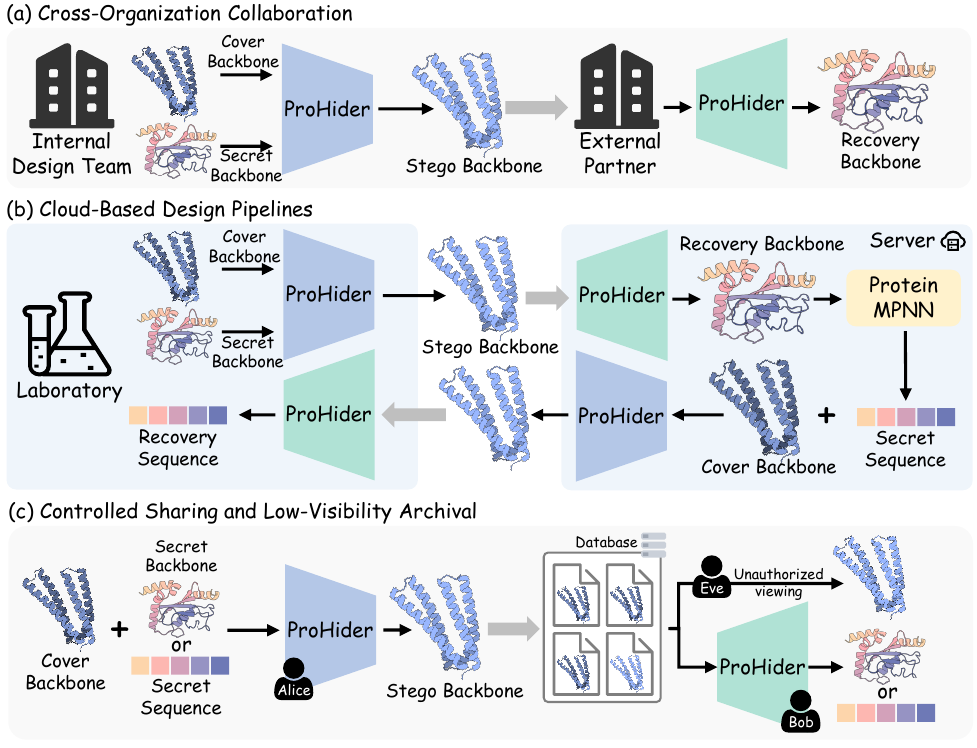}
    \Description{Three practical use cases of protein steganography: cross-organization collaboration, cloud-based design pipelines, and controlled archival.}
    \vspace{-1.5em}
    \caption{
    \textbf{Practical use cases of protein steganography.}
    \textbf{(a)} An internal design team packages a candidate backbone into a cover-like carrier for handoff to an external collaborator, who decodes the recovered design asset. 
    \textbf{(b)} A laboratory and an authorized server-side worker exchange intermediate backbone and sequence payloads through stego representations around a ProteinMPNN design stage. 
    \textbf{(c)} A pre-publication backbone or sequence is staged among other structure assets and later decoded for authorized use.
    }
    \vspace{-1.0em}
    \label{fig:practical_use_cases}
\end{figure}

Figure~\ref{fig:practical_use_cases} illustrates three use cases: design handoff across organizations, service-facing computation, and controlled staging. Across these settings, the stego backbone has a bounded, well-defined role. It carries the payload to an authorized endpoint, is decoded, and is then discarded; downstream design proceeds with the recovered backbone or sequence. Encryption, access control, and provenance can operate alongside this representation layer to protect the surrounding workflow.

\subsubsection{Cross-Organization Design Handoff}
\label{app:use_case_collaboration}

A protein-design team may need to transfer a candidate backbone to an external collaborator for sequence design, computational evaluation, or expert review. As shown in Figure~\ref{fig:practical_use_cases}(a), the team packages the candidate inside an unrelated, globally cover-like backbone. The collaborator decodes the payload locally and continues the workflow with the recovered backbone. Intermediate infrastructure consequently handles a carrier representation whose visible fold is separated from the design asset selected by the team.

\subsubsection{Cloud-Based Design Pipelines}
\label{app:use_case_cloud}

Service-facing protein design creates natural boundaries between laboratories, staging infrastructure, and authorized compute workers. In Figure~\ref{fig:practical_use_cases}(b), a laboratory encodes a backbone before it enters shared service ingress. The authorized server-side worker decodes it, applies ProteinMPNN, and packages the resulting sequence into a fresh cover backbone for the return path. ProHider thereby provides a protein-native representation for the transfer and staging portions of a cloud workflow, while each authorized compute stage operates on the recovered design asset.

\subsubsection{Low-Visibility Staging}
\label{app:use_case_archival}

Pre-publication backbones, scaffold variants, and selected sequences may also be staged among larger collections of protein structures before authorized retrieval. In Figure~\ref{fig:practical_use_cases}(c), Alice stores a stego backbone whose visible geometry follows the selected cover, and Bob later decodes the hidden structure or sequence. The database therefore holds the protected asset in a low-visibility protein representation until it reaches the next design stage.

\subsection{Input Embedder Details}
\label{app:input-embedder-details}
The shared input embedder $\mathcal{I}(\cdot)$ maps either a backbone structure or a discrete amino-acid sequence into the latent space used by both the encoder and decoder. For a structural input $X\in\mathbb{R}^{L\times A\times 3}$ with $A=4$ backbone atoms, the embedder returns residue tokens $T\in\mathbb{R}^{L\times d_t}$, residue-pair biases $Z\in\mathbb{R}^{L\times L\times d_z}$, and atom-level features $M\in\mathbb{R}^{L\times A\times d_m}$. For a discrete sequence, it returns only residue tokens and sets geometry-dependent outputs to $\varnothing$.

\noindentparagraph{Structural branch.}
For each residue $i$, we first build a single-residue feature $r_i$ from the flattened local backbone coordinates and a positional encoding:
\begin{equation}
r_i=\phi_r\!\left([\mathrm{vec}(X_i),\mathrm{PE}(i)]\right),
\end{equation}
where $\phi_r(\cdot)$ is an MLP. Let $c_i$ denote the residue center computed from the backbone atoms. The pair representation combines projected residue features, relative-position embeddings, and radial distance features:
\begin{equation}
Z_{ij}
=
\phi_z\!\left(
W_i r_i + W_j r_j
+ E_{\mathrm{rel}}(i-j)
+ W_r\,\mathrm{RBF}\!\left(\lVert c_i-c_j\rVert_2\right)
\right).
\end{equation}
Here, $\mathrm{RBF}(\cdot)$ denotes radial basis expansion, $E_{\mathrm{rel}}(i-j)$ is a learnable relative-position embedding, and $W_i,W_j,W_r$ are learnable projections.

We then construct atom-level hidden states using a lightweight non-equivariant atom-attention encoder. Each atom $p=(i,a)$ is initialized from its local coordinate, atom identity, and residue context:
\begin{equation}
m_{i,a}^{(0)}
=
\phi_m\!\left([X_{i,a}-c_i, e_a, r_i]\right),
\end{equation}
where $e_a$ is the embedding of the backbone atom type. For an atom pair $p=(i,a)$ and $q=(j,b)$, the atom-attention bias is constructed from the residue-pair bias, atom-pair distance, relative residue position, and atom-type pair:
\begin{equation}
b_{pq}
=
\phi_b\!\left(
[z_{ij},\mathrm{RBF}(\lVert X_{i,a}-X_{j,b}\rVert_2),
E_{\mathrm{rel}}(i-j),E_{\mathrm{atom}}(a,b)]
\right).
\end{equation}
At layer $\ell$, atom attention is computed as
\begin{gather}
q_p^{(\ell)}=W_Q m_p^{(\ell)},\qquad
k_q^{(\ell)}=W_K m_q^{(\ell)},\qquad
v_q^{(\ell)}=W_V m_q^{(\ell)},\\
\alpha_{pq}^{(\ell)}
=
\mathrm{Softmax}_{q}\!\left(
\frac{q_p^{(\ell)} {k_q^{(\ell)}}^\top}{\sqrt{d}}
+ w_b^\top b_{pq}
\right),\\
m_p^{(\ell+1)}
=
m_p^{(\ell)}
+ W_O\sum_q \alpha_{pq}^{(\ell)}v_q^{(\ell)}
+ \mathrm{FFN}\!\left(\mathrm{LN}(m_p^{(\ell)})\right).
\end{gather}
Multi-head attention is used in implementation; the equations above omit the head index for clarity. The final atom states are reshaped into $M$, and residue tokens are obtained by pooling atom states within each residue and adding the single-residue feature:
\begin{equation}
\begin{aligned}
M_i&=[m_{i,1}^{(N)},\ldots,m_{i,A}^{(N)}],\\
T_i^{\mathrm{struct}}
&=
\mathrm{Linear}\!\left(\mathrm{Pool}(M_i)\right)
+ \mathrm{Linear}(r_i).
\end{aligned}
\end{equation}

\noindentparagraph{Discrete branch.}
For a discrete sequence $y=\{y_i\}_{i=1}^{L}$, the model uses a learnable residue embedding plus positional encoding:
\begin{equation}
T_i^{\mathrm{disc}}
=
\mathrm{Emb}(y_i)+\mathrm{Linear}(\mathrm{PE}(i)).
\end{equation}
No residue-pair or atom-level geometric representation is constructed for discrete inputs, so the embedder outputs $(T,\varnothing,\varnothing)$.

\subsection{Pair-Bias Attention Backbone}
\label{app:pair-bias-attn-details}
The function $\mathcal{H}_{\mathrm{pair}}(\cdot)$ denotes a stack of pair-bias attention layers that refine residue-token representations using residue-pair geometry. Given residue tokens $u^{(0)}=T$ and a pair bias $Z$, each layer injects the projected pair representation into the attention logits:
\begin{gather}
Q_i^{(\ell,h)}=W_Q^{(\ell,h)}\mathrm{LN}(u_i^{(\ell)}),\\
K_j^{(\ell,h)}=W_K^{(\ell,h)}\mathrm{LN}(u_j^{(\ell)}),\qquad
V_j^{(\ell,h)}=W_V^{(\ell,h)}\mathrm{LN}(u_j^{(\ell)}),\\
\beta_{ij}^{(\ell,h)}
=
{w_b^{(\ell,h)}}^\top \mathrm{LN}(Z_{ij}),\\
a_{ij}^{(\ell,h)}
=
\mathrm{Softmax}_{j}\!\left(
\frac{Q_i^{(\ell,h)} {K_j^{(\ell,h)}}^\top}{\sqrt{d_h}}
+ \beta_{ij}^{(\ell,h)}
\right),\\
o_i^{(\ell)}
=
W_O^{(\ell)}
\operatorname*{Concat}_{h}
\left(\sum_j a_{ij}^{(\ell,h)}V_j^{(\ell,h)}\right).
\end{gather}
The token update uses residual attention and a feed-forward transition:
\begin{gather}
\bar u_i^{(\ell)} = u_i^{(\ell)} + o_i^{(\ell)},\\
u_i^{(\ell+1)}
=
\bar u_i^{(\ell)}
+ \mathrm{FFN}^{(\ell)}\!\left(\mathrm{LN}(\bar u_i^{(\ell)})\right).
\end{gather}
After $N_{\mathrm{pair}}$ layers, $\mathcal{H}_{\mathrm{pair}}(t,z)=u^{(N_{\mathrm{pair}})}$. Compared with the full AlphaFold3-style pair stack, this block keeps the pair tensor as an attention bias and omits triangular multiplicative and triangular attention updates. ProHider uses $z$ to guide residue-token communication and downstream atom-level perturbation, allowing a lighter design than a full structure-prediction stack.

\subsection{Atom Perturbation Injector Details}
\label{app:api-details}
AP-Injector translates the fused residue representation $h$ into atom-specific coordinate perturbations of the cover backbone. The residue-to-atom broadcasting operator $\mathcal{B}(\cdot)$ copies each residue feature to its associated backbone atoms:
\begin{equation}
\mathcal{B}(h)_{i,a}=h_i,\qquad a=1,\ldots,A.
\end{equation}
The initial atom writer state combines broadcast residue information with atom-level cover features:
\begin{equation}
H^{(0)}
=
\mathrm{Linear}\!\left(\mathcal{B}(h)\right)+M^c.
\end{equation}

For atom pairs $p=(i,a)$ and $q=(j,b)$, the atom-level attention bias used in the main text is instantiated as
\begin{equation}
\begin{aligned}
B_{\mathrm{atom},pq}
&=
\Phi_{\mathrm{bias}}(\tilde Z,X^c)_{pq}\\
&=
\phi_{\mathrm{bias}}\!\left(
[W_z\tilde Z_{ij},\Psi_{\mathrm{rel}}(X^c_{i,a},X^c_{j,b}),
E_{\mathrm{edge}}(i,j,a,b)]
\right).
\end{aligned}
\end{equation}
Here, $W_z\tilde Z_{ij}$ projects the fused pair bias to the atom level. The relative feature map $\Psi_{\mathrm{rel}}(\cdot)$ includes atom-pair displacement and radial distance expansions. The edge embedding $E_{\mathrm{edge}}(i,j,a,b)$ distinguishes same-residue, neighboring-residue, backbone-bond, and nonlocal atom pairs in the cover.

The atom-level cross-attention block $\mathcal{H}_{\mathrm{atom}}^{\mathrm{cross}}(\cdot)$ uses the writer state as queries and cover atom features as keys and values. For layer $\ell$,
\begin{gather}
Q^{(\ell)}=W_Q H^{(\ell)},\qquad
K^{(\ell)}=W_K M^c,\qquad
V^{(\ell)}=W_V M^c,\\
\mathrm{CrossAttn}^{(\ell)}
=
\mathrm{Softmax}\!\left(
\frac{Q^{(\ell)} {K^{(\ell)}}^\top}{\sqrt{d}}
+ B_{\mathrm{atom}}
\right)V^{(\ell)},\\
H^{(\ell+1)}
=
H^{(\ell)}
+ \mathrm{FFN}^{(\ell)}
\!\left(\mathrm{LN}\!\left(\mathrm{CrossAttn}^{(\ell)}\right)\right).
\end{gather}
This update is applied for $\ell=0,\ldots,N_{\mathrm{atom}}-1$.
After the final layer, AP-Injector predicts coordinate offsets through a feature-wise modulation gate:
\begin{gather}
G=\mathrm{Softmax}\!\left(\mathrm{MLP}(H^{(N_{\mathrm{atom}})})\right),\\
\widehat H=H^{(N_{\mathrm{atom}})}\odot G,\\
\Delta X=\mathrm{MLP}(\widehat H).
\end{gather}
The softmax is applied over the feature dimension. This gate redistributes perturbation capacity across atom-specific feature channels and controls the representation presented to the coordinate head.

% Schedule the two wide tables for the start of the results pages.
\begin{table*}[t]
\centering
\vspace{-1.0em}
\caption{Full ablation results for key ProHider channel components. ``Self-attention writer'' denotes the tested replacement for AP-Injector. The top panel reports fidelity between cover and stego structures, and the bottom panel reports secret recovery quality.}
\label{tab:ablation-full-results}
\small
\setlength{\tabcolsep}{4pt}
\renewcommand{\arraystretch}{1.12}
\resizebox{\textwidth}{!}{%
\begin{tabular}{clcccccccccc}
\toprule
\multirow{7}{*}{\rotatebox[origin=c]{90}{\textbf{Cover/Stego}}}
& & \multicolumn{2}{c}{CAMEO~\cite{cameo}} & \multicolumn{2}{c}{CASP14~\cite{casp14}} & \multicolumn{2}{c}{CASP15~\cite{casp15}} & \multicolumn{2}{c}{CASP16~\cite{casp16}} & \multicolumn{2}{c}{Avg} \\
\cmidrule(lr){3-4}\cmidrule(lr){5-6}\cmidrule(lr){7-8}\cmidrule(lr){9-10}\cmidrule(lr){11-12}
& Variant & RMSD$\downarrow$ & TM-score$\uparrow$ & RMSD$\downarrow$ & TM-score$\uparrow$ & RMSD$\downarrow$ & TM-score$\uparrow$ & RMSD$\downarrow$ & TM-score$\uparrow$ & RMSD$\downarrow$ & TM-score$\uparrow$ \\
\cmidrule(lr){2-12}
& self-attention writer & 0.4007 & 0.9857 & 0.3324 & 0.9878 & 0.3811 & 0.9777 & 0.6390 & 0.9779 & 0.4383 & 0.9823 \\
& w/o secret-pair fusion & \textbf{0.2461} & \textbf{0.9968} & \textbf{0.2278} & \textbf{0.9969} & \textbf{0.2622} & \textbf{0.9964} & \textbf{0.2712} & \textbf{0.9970} & \textbf{0.2518} & \textbf{0.9968} \\
& w/o pair-recovery head & \underline{0.3370} & 0.9935 & \underline{0.2489} & 0.9896 & \underline{0.2993} & 0.9949 & 0.3565 & \underline{0.9941} & \underline{0.3104} & \underline{0.9930} \\
& w/o bond loss & 0.4006 & 0.9930 & 0.3705 & \underline{0.9936} & 0.4242 & 0.9940 & 0.4505 & 0.9812 & 0.4115 & 0.9904 \\
& Full & 0.3452 & \underline{0.9943} & 0.2548 & 0.9899 & 0.3350 & \underline{0.9952} & \underline{0.3467} & 0.9925 & 0.3204 & \underline{0.9930} \\
\cmidrule{1-12}
\multirow{7}{*}{\rotatebox[origin=c]{90}{\textbf{Secret/Recovery}}}
& & \multicolumn{2}{c}{CAMEO~\cite{cameo}} & \multicolumn{2}{c}{CASP14~\cite{casp14}} & \multicolumn{2}{c}{CASP15~\cite{casp15}} & \multicolumn{2}{c}{CASP16~\cite{casp16}} & \multicolumn{2}{c}{Avg} \\
\cmidrule(lr){3-4}\cmidrule(lr){5-6}\cmidrule(lr){7-8}\cmidrule(lr){9-10}\cmidrule(lr){11-12}
& Variant & RMSD$\downarrow$ & TM-score$\uparrow$ & RMSD$\downarrow$ & TM-score$\uparrow$ & RMSD$\downarrow$ & TM-score$\uparrow$ & RMSD$\downarrow$ & TM-score$\uparrow$ & RMSD$\downarrow$ & TM-score$\uparrow$ \\
\cmidrule(lr){2-12}
& self-attention writer & 1.4226 & 0.8953 & 1.2084 & 0.8883 & 1.3031 & 0.8454 & 2.7555 & 0.7982 & 1.6724 & 0.8568 \\
& w/o secret-pair fusion & 1.0714 & 0.9485 & 0.9337 & 0.9524 & 1.2225 & 0.9370 & 1.4031 & \textbf{0.9408} & 1.1577 & \underline{0.9447} \\
& w/o pair-recovery head & 0.9705 & 0.9536 & \underline{0.7231} & 0.9219 & 0.9519 & 0.9518 & \underline{1.2782} & \underline{0.9407} & \underline{0.9809} & 0.9420 \\
& w/o bond loss & \underline{0.9555} & \underline{0.9611} & 0.8802 & \textbf{0.9648} & \underline{0.9406} & \underline{0.9646} & 1.9772 & 0.8824 & 1.1884 & 0.9432 \\
& Full & \textbf{0.9226} & \textbf{0.9635} & \textbf{0.7141} & \underline{0.9602} & \textbf{0.8941} & \textbf{0.9722} & \textbf{1.0922} & 0.9404 & \textbf{0.9057} & \textbf{0.9591} \\
\bottomrule
\end{tabular}%
}
\end{table*}

\subsection{Decoder and Recovery Heads}
\label{app:decoder-details}
The decoder first embeds the stego structure and refines its residue tokens with the same pair-bias attention backbone:
\begin{gather}
(T^{\mathrm{stego}},Z^{\mathrm{stego}},M^{\mathrm{stego}})
=
\mathcal{I}(X^{\mathrm{stego}}),\\
h^d=\mathcal{H}_{\mathrm{pair}}(T^{\mathrm{stego}},Z^{\mathrm{stego}}).
\end{gather}
It then dispatches $h^d$ to modality-specific recovery heads.

\noindentparagraph{Atomic Secret Revealer.}
For structural payloads, AS-Revealer $\mathcal{R}(\cdot)$ mirrors the atom-level design used by AP-Injector, but performs reconstruction from the stego representation. We initialize atom states as
\begin{equation}
H_R^{(0)}
=
\mathrm{Linear}\!\left(\mathcal{B}(h^d)\right)+M^{\mathrm{stego}}.
\end{equation}
The recovery bias is constructed from the stego pair representation and stego coordinates:
\begin{equation}
B_R=\Phi_{\mathrm{bias}}(Z^{\mathrm{stego}},X^{\mathrm{stego}}).
\end{equation}
AS-Revealer then applies atom-level self-attention with this bias:
\begin{gather}
Q_R^{(\ell)}=W_Q H_R^{(\ell)},\qquad
K_R^{(\ell)}=W_K H_R^{(\ell)},\qquad
V_R^{(\ell)}=W_V H_R^{(\ell)},\\
\mathrm{SelfAttn}_R^{(\ell)}
=
\mathrm{Softmax}\!\left(
\frac{Q_R^{(\ell)} {K_R^{(\ell)}}^\top}{\sqrt d}
+B_R
\right)V_R^{(\ell)},\\
H_R^{(\ell+1)}
=
H_R^{(\ell)}
+ \mathrm{FFN}^{(\ell)}
\!\left(\mathrm{LN}(\mathrm{SelfAttn}_R^{(\ell)})\right).
\end{gather}
The recovered secret backbone is predicted from the final atom states:
\begin{equation}
\widehat X^s
=
\mathrm{MLP}(H_R^{(N_R)}).
\end{equation}

\noindentparagraph{Discrete sequence head.}
For sequence payloads, the recovery head is a lightweight token classifier:
\begin{equation}
\hat y_i
=
\mathrm{Softmax}\!\left(
\mathrm{MLP}(\mathrm{LN}(h_i^d))
\right),
\end{equation}
where $\hat y_i\in\mathbb{R}^{\mathcal V_{\rm aa}}$ is the predicted amino-acid distribution at residue position $i$.

\noindentparagraph{Auxiliary pair-bias recovery head.}
For structural hiding, the decoder also predicts a residue-pair representation as an auxiliary training signal:
\begin{equation}
\widehat Z_{ij}^{\mathrm{secret}}
=
\mathcal{P}(h^d)_{ij}
=
\phi_P\!\left(
[h_i^d,h_j^d,h_i^d-h_j^d,h_i^d\odot h_j^d]
\right).
\end{equation}
This head is supervised against the secret pair bias during training and encourages $h^d$ to retain relational geometry useful for structural recovery.

\subsection{Data Processing and Pairing Protocol}
\label{app:data-processing}

Following FrameFlow~\cite{frameflow}, we preprocess PDB structures~\cite{PDB} and treat each chain as a separate sample. We retain chains with valid backbone coordinates and 60--512 modeled residues. We exclude chains with more than 40\% sequence similarity to any CAMEO, CASP14, CASP15, or CASP16 test sequence. The resulting training set contains 61,522 chains.

\noindentparagraph{Benchmark pairing.}
We group training chains by length and permute secret assignments within each batch so that no chain is paired with itself. If too few chains have the target length, we crop a longer cover to the secret length. The crop starts at a uniformly sampled position during training and at the N-terminus during evaluation.

\noindentparagraph{Deployment-time cover provisioning.}
The PDB protocol above constructs reproducible training and evaluation pairs. In practical deployment, a sender can instead sample a fresh de novo backbone of the required length $L$ with a length-conditioned backbone generator such as RFdiffusion~\cite{RFdiffusion2023}. Beyond conditioning on $L$, the cover is generated independently of the secret content. If the sampled coordinates and any sampling metadata sufficient to reproduce them are kept private, this strategy supplies a compatible carrier without selecting or cropping an identifiable database protein and avoids direct retrieval of an exact database source cover for coordinate-wise comparison with the stego backbone. Cover generation occurs upstream of ProHider and leaves the hiding and recovery mechanism unchanged. It changes the provenance of the cover rather than the equal-length interface: the transmitted residue count, and hence the payload length $L$, remains public.

\subsection{Training Details}
\label{app:training-details}

We train ProHider with the Adam optimizer using a learning rate of $5\times 10^{-5}$ and a batch size of $8$. Training is run for $200$ epochs on four NVIDIA GeForce RTX 5090 GPUs.

\begin{table*}[t]
\centering
\caption{Robustness of structure hiding to stego relaxation post-processing. The top panel reports carrier fidelity, and the bottom panel reports secret recovery quality.}
\vspace{-0.5em}
\label{tab:relax-robustness}
\scriptsize
\setlength{\tabcolsep}{3.5pt}
\renewcommand{\arraystretch}{0.98}
\resizebox{\textwidth}{!}{%
\begin{tabular}{ccccccccccccc}
\toprule
\multirow{5}{*}{\raisebox{-2.6em}{\rotatebox[origin=c]{90}{\textbf{Stego}}}}
& \multicolumn{2}{c}{Relax Setting} & \multicolumn{2}{c}{CAMEO~\cite{cameo}} & \multicolumn{2}{c}{CASP14~\cite{casp14}} & \multicolumn{2}{c}{CASP15~\cite{casp15}} & \multicolumn{2}{c}{CASP16~\cite{casp16}} & \multicolumn{2}{c}{Avg} \\
\cmidrule(lr){2-3}\cmidrule(lr){4-5}\cmidrule(lr){6-7}\cmidrule(lr){8-9}\cmidrule(lr){10-11}\cmidrule(lr){12-13}
& train & test & RMSD$\downarrow$ & TM-score$\uparrow$ & RMSD$\downarrow$ & TM-score$\uparrow$ & RMSD$\downarrow$ & TM-score$\uparrow$ & RMSD$\downarrow$ & TM-score$\uparrow$ & RMSD$\downarrow$ & TM-score$\uparrow$ \\
\cmidrule(lr){2-13}
& $\times$ & $\times$ & 0.3452 & 0.9943 & 0.2548 & 0.9899 & 0.3350 & 0.9952 & 0.3467 & 0.9925 & 0.3204 & 0.9930 \\
& $\times$ & $\checkmark$ & -- & -- & -- & -- & -- & -- & -- & -- & -- & -- \\
& $\checkmark$ & $\checkmark$ & 0.3681 & 0.9912 & 0.3901 & 0.9894 & 0.3473 & 0.9935 & 0.3918 & 0.9929 & 0.3743 & 0.9917 \\
\cmidrule{1-13}
\multirow{5}{*}{\raisebox{-2.9em}{\rotatebox[origin=c]{90}{\textbf{Recovery}}}}
& \multicolumn{2}{c}{Relax Setting} & \multicolumn{2}{c}{CAMEO~\cite{cameo}} & \multicolumn{2}{c}{CASP14~\cite{casp14}} & \multicolumn{2}{c}{CASP15~\cite{casp15}} & \multicolumn{2}{c}{CASP16~\cite{casp16}} & \multicolumn{2}{c}{Avg} \\
\cmidrule(lr){2-3}\cmidrule(lr){4-5}\cmidrule(lr){6-7}\cmidrule(lr){8-9}\cmidrule(lr){10-11}\cmidrule(lr){12-13}
& train & test & RMSD$\downarrow$ & TM-score$\uparrow$ & RMSD$\downarrow$ & TM-score$\uparrow$ & RMSD$\downarrow$ & TM-score$\uparrow$ & RMSD$\downarrow$ & TM-score$\uparrow$ & RMSD$\downarrow$ & TM-score$\uparrow$ \\
\cmidrule(lr){2-13}
& $\times$ & $\times$ & 0.9226 & 0.9635 & 0.7141 & 0.9602 & 0.8941 & 0.9722 & 1.0922 & 0.9404 & 0.9057 & 0.9591 \\
& $\times$ & $\checkmark$ & 1.6231 & 0.8928 & 2.1078 & 0.9112 & 2.8541 & 0.8381 & 3.3890 & 0.7848 & 2.4935 & 0.8567 \\
& $\checkmark$ & $\checkmark$ & 0.8649 & 0.9518 & 0.8439 & 0.9510 & 0.8758 & 0.9627 & 1.1513 & 0.9424 & 0.9340 & 0.9520 \\
\bottomrule
\end{tabular}%
}
\end{table*}

\begin{table*}[t]
\centering
% \vspace{-1.0em}
\caption{Downstream task performance of the secret proteins and the recovered proteins.}
\vspace{-1.0em}
\label{tab:downstream-results}
\small
\setlength{\tabcolsep}{5pt}
\renewcommand{\arraystretch}{1.12}
\resizebox{0.92\textwidth}{!}{%
\begin{tabular}{lcccccccc}
\toprule
& \multicolumn{3}{c}{Fold Classification} & \multirow{2}{*}{Enzyme Reaction} & \multicolumn{3}{c}{Gene Ontology} & \multirow{2}{*}{Enzyme Commission} \\
\cmidrule(lr){2-4}\cmidrule(lr){6-8}
& Fold & Superfamily & Family &  & BP & MF & CC &  \\
\midrule
Secret & 55.93 & 77.84 & 99.78 & 88.29 & 0.4579 & 0.6303 & 0.4595 & 0.8199 \\
Recovery & 55.68 & 77.73 & 99.78 & 87.49 & 0.4503 & 0.6131 & 0.4672 & 0.8131 \\
\bottomrule
\end{tabular}%
}
\end{table*}

\subsection{Additional Results}
\label{app:additional-results}

\subsubsection{Full Ablation Results}
\label{app:ablation-full}

Table~\ref{tab:ablation-full-results} reports the full benchmark ablation results corresponding to the averaged summary in Table~\ref{tab:ablation-studies}.

\subsubsection{Robustness to Relaxation Post-processing}

We apply FastRelax to stego structures before decoding to simulate structural post-processing and measure payload recovery after refinement. A differentiable relaxation operation during training provides the corresponding robustness mechanism.

Table~\ref{tab:relax-robustness} shows that applying relaxation only at test time causes a substantial performance drop. Compared with the no-relax setting, the average secret--recovery RMSD increases from 0.9057 to 2.4935, while the average TM-score decreases from 0.9591 to 0.8567. These results indicate that post-processing can noticeably perturb the embedded geometric signal and make direct decoding substantially harder when the model is not trained to handle such distribution shifts. In contrast, introducing relaxation during training clearly improves robustness to post-processing. Under the matched train-relax and test-relax setting, the average recovery RMSD drops to 0.9340 and the average TM-score recovers to 0.9520, which is close to the original no-relax performance. This result suggests that incorporating differentiable relaxation into training effectively helps the encoder--decoder adapt to structural refinement and preserve recoverable hidden information after post-processing.

\subsubsection{Downstream Semantic Preservation}

Beyond geometric similarity, we evaluate whether recovered structures preserve the downstream biological semantics of the original secret structures. Table~\ref{tab:downstream-results} compares CDConv~\cite{fan2023cdconv} performance using secret and recovered structures. The recovered structures closely match the secret structures on fold classification, enzyme reaction prediction, Gene Ontology prediction, and Enzyme Commission prediction, demonstrating preservation of both backbone geometry and learned biological semantics.

\vspace{-0.8em}
\subsubsection{Computational Cost Analysis}
\label{app:compute-cost}

Table~\ref{tab:compute-cost} reports the parameter count and FLOPs of the full hide-and-recover pipeline, with FLOPs measured on length-\(200\) cover--secret pairs. ProHider has a compact parameter size of 1.459M, smaller than Weng~\cite{weng}, FoldMark~\cite{foldmark}, and MolMark~\cite{molmark}. Its FLOPs are higher than lightweight multimedia baselines due to protein-geometry-aware modules, but much lower than FoldMark~\cite{foldmark} and MolMark~\cite{molmark}, indicating a reasonable computational cost for improved structure hiding performance.

\begin{table}[H]
\centering
\caption{
\textbf{Computational cost comparison for structure-in-structure hiding.} FLOPs are measured for a single cover--secret pair with sequence length \(L=200\). 
}
\vspace{-0.5em}
\label{tab:compute-cost}
\footnotesize
\setlength{\tabcolsep}{4pt}
\renewcommand{\arraystretch}{1.08}
\begin{tabular*}{0.92\columnwidth}{@{\extracolsep{\fill}}lcc}
\toprule
Method & Params (M) & FLOPs (G) \\
\midrule
HiDDeN~\cite{Zhu2018HiDDeN} & 0.568 & 0.678 \\
Weng~\cite{weng} & 32.123 & 2.447 \\
Baluja~\cite{Baluja2017} & 0.297 & 0.356 \\
FoldMark~\cite{foldmark} & 9.949 & 78.773 \\
MolMark~\cite{molmark} & 17.838 & 28.285 \\
ProHider (Ours) & 1.459 & 14.664 \\
\bottomrule
\end{tabular*}
\end{table}

%%%%%%%%%%%%%%%%%%%%%%%%%%%%%%%%%%%%%%%%%%%%%%%%%%%%%%%%%%%%

\end{document}